%% file: main.tex
\PassOptionsToPackage{table}{xcolor}
\documentclass[10pt,twocolumn,letterpaper]{article}

\usepackage{cvpr}
\input{preamble}

\definecolor{cvprblue}{rgb}{0.21,0.49,0.74}
\usepackage[pdfusetitle,pagebackref,breaklinks,colorlinks,allcolors=cvprblue]{hyperref}

\def\confName{CVPR}
\def\confYear{2027}

\title{Wander, Don’t Drift: Controlling Radial Excess in Latent Reasoning}%
\author{%
  Yuwen Hao\textsuperscript{1,a}\quad
  Jindong Li\textsuperscript{1}\quad
  Peiyang Shi\textsuperscript{2}\quad
  Jinchang Zhu\textsuperscript{1}\quad
  Menglin Yang\textsuperscript{1,b,\textdagger}\\[0.45em]
  {\normalsize
    \textsuperscript{1}\,The Hong Kong University of Science and Technology (Guangzhou)\quad
    \textsuperscript{2}\,AHS IFI}\\[0.45em]
  {\small
    \textsuperscript{a}\,\texttt{yhao481@connect.hkust-gz.edu.cn}\qquad
    \textsuperscript{b}\,\texttt{menglinyang@hkust-gz.edu.cn}}\\[0.15em]
  {\small \textsuperscript{\textdagger}\,Corresponding author}%
}%
\hypersetup{pdfauthor={Yuwen Hao, Jindong Li, Peiyang Shi, Jinchang Zhu, Menglin Yang}}%

\begin{document}
\maketitle

\begin{abstract}
\input{sections/sec-0_Abstract}
\end{abstract}

\input{sections/sec-1_Introduction}

\input{sections/sec-2_Related-Work}

\input{sections/sec-3_Method}
\input{sections/sec-4_Experiment}
\input{sections/sec-5_Discussions}

\input{sections/sec-6_Conclusion}

\clearpage
\section*{LLM Usage Statement}
OpenAI Codex was used to assist with manuscript editing and language polishing, LaTeX formatting, and code writing. The authors retain full responsibility for the scientific content, results, and conclusions.

{
  \small
  \bibliographystyle{ieeenat_fullname}
  \bibliography{references}
}

\clearpage
\input{sections/sec-7_Appendix}

\end{document}

%% file: preamble.tex
\usepackage{mathtools}
\usepackage{amsthm}
\usepackage{nicefrac}       
\usepackage{microtype}      
\usepackage{array}
\usepackage{multirow}
\usepackage{placeins}
\usepackage{listings}
\usepackage[most]{tcolorbox}
\usepackage{needspace}
\tcbuselibrary{listings,breakable,skins}

\definecolor{lightblue}{RGB}{235,245,255}
\definecolor{lightorange}{RGB}{235,245,255}
\definecolor{darkblue}{RGB}{0,45,110}
\definecolor{mycolor_ref}{RGB}{220,0,120}
\definecolor{mycolor_1}{RGB}{0,0,230}
\definecolor{mycolor_2}{RGB}{50,150,0}

\theoremstyle{plain}
\newtheorem{theorem}{Theorem}[section]
\newtheorem{proposition}[theorem]{Proposition}

\theoremstyle{definition}

\theoremstyle{remark}

\lstdefinelanguage{udiff}{
  morecomment=[f][\color{red!70!black}]{-},
  morecomment=[f][\color{green!50!black}]{+},
  morecomment=[f][\color{blue!60!black}]{@@},
  morecomment=[f][\color{gray!70}]{---},
  morecomment=[f][\color{gray!70}]{+++},
}

\lstdefinestyle{promptdiff}{
  language=udiff,
  basicstyle=\ttfamily\scriptsize,
  columns=fullflexible,
  keepspaces=true,
  showstringspaces=false,
  breaklines=true,
  breakatwhitespace=false,
  tabsize=2,
}

\newtcblisting{PromptDiffBox}[2][]{%
  enhanced,
  breakable,
  colback=black!2,
  colframe=black!35,
  boxrule=0.35pt,
  arc=1.2mm,
  left=1.2mm,right=1.2mm,top=0.8mm,bottom=0.8mm,
  fonttitle=\bfseries\footnotesize,
  title={#2},
  listing only,
  listing options={style=promptdiff},
  #1
}

%% file: sections/sec-0_Abstract.tex
Large Language Model (LLM) implicit reasoning, which performs multi-step computation in continuous latent space, has emerged as a promising alternative to traditional language-based reasoning for its superior efficiency and potential for advanced planning. 
However, existing implicit reasoning paradigms often suffer from latent instability: as the latent-token budget increases, intermediate states may drift. We propose \textbf{WANDER}, a lightweight geometric regularizer that treats latent tokens as a sample-specific trajectory and applies a hinge-style penalty around its centroid. The penalty targets only radial excess beyond a prescribed radius, providing a soft centripetal bias against excessive excursions during training. States within the radius incur zero individual hinge cost, allowing distinct intermediate representations to attain zero regularization loss without coinciding at the centroid.
Extensive experiments on several reasoning benchmarks (e.g., GSM8K and SVAMP)  show that WANDER improves the stability and performance of implicit reasoning, especially under larger latent-token budgets. WANDER requires no auxiliary decoder, modifies no inference procedure, and introduces zero decoding overhead. These results validate the effectiveness of geometric constraints in latent space, providing a robust foundation for scaling ``thinking'' steps in LLMs.

%% file: sections/sec-1_Introduction.tex
\section{Introduction}
\label{sec:Introduction}

Large Language Models (LLMs) have demonstrated remarkable capabilities in complex reasoning tasks, largely driven by the Chain-of-Thought (CoT) paradigm~\cite{2022_NeurIPS_CoT_Chain-of-thought-Prompting-Elicits-Reasoning-in-Large-Language-Models}, which encourages models to externalize intermediate reasoning steps in natural language. 
This explicit reasoning approach has been further enhanced through test-time scaling strategies, such as self-consistency~\cite{wang2022Self} and search-based methods like Tree-of-Thoughts~\cite{yaoTree,besta2024Graph}, 
However, explicit reasoning in language space faces fundamental limitations: intermediate thoughts must be serialized into discrete tokens, forcing models to allocate substantial computational resources to linguistic fluency rather than actual reasoning computation. This leads to practical issues, including high latency, overthinking on simple problems~\cite{cuadron2025The,hong2025,sui2025}, and unfaithful reasoning traces that do not reflect the model's true internal computation~\cite{turpin2024}.

\begin{figure}[!t]
  \centering

  \begin{minipage}[t]{0.48\textwidth}
    \centering
    \includegraphics[width=\linewidth, trim=3 3 3 3, clip]{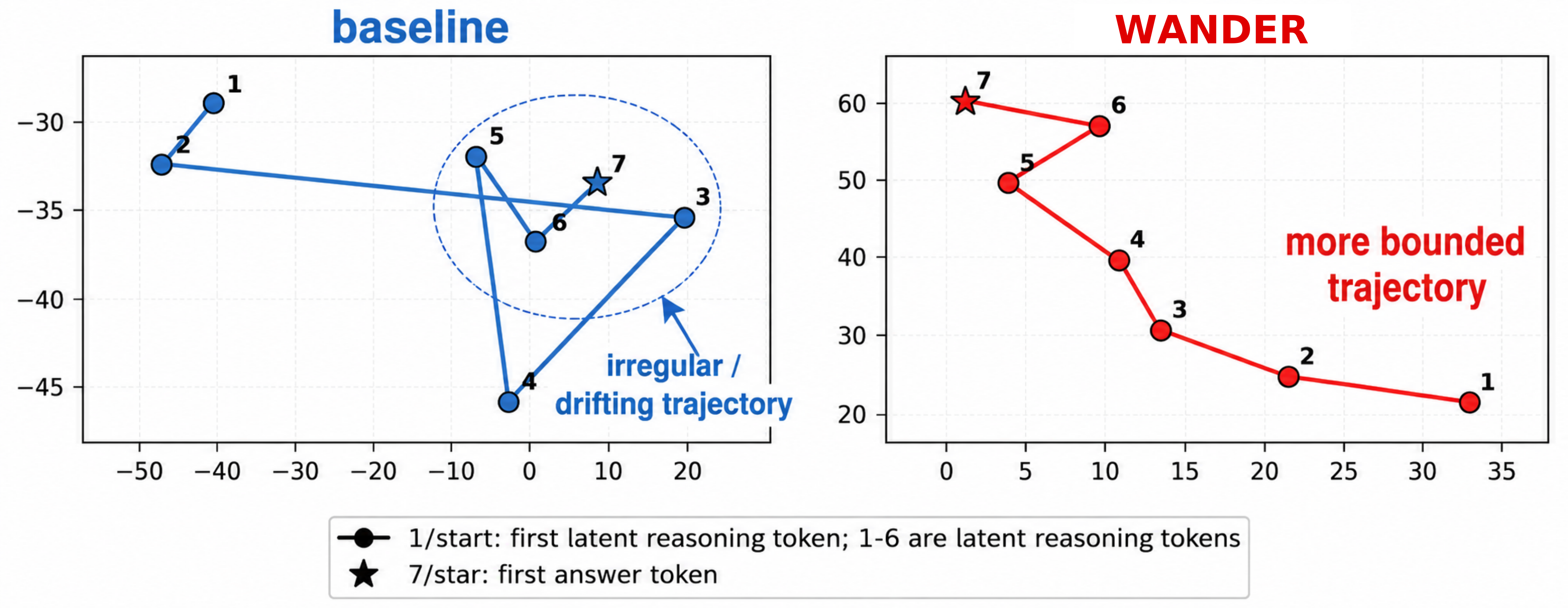}
    \small \textbf{(a)} GSM8K.
  \end{minipage}
\hfill
  \begin{minipage}[t]{0.48\textwidth}
    \centering
    \includegraphics[width=\linewidth, trim=3 3 3 3, clip]{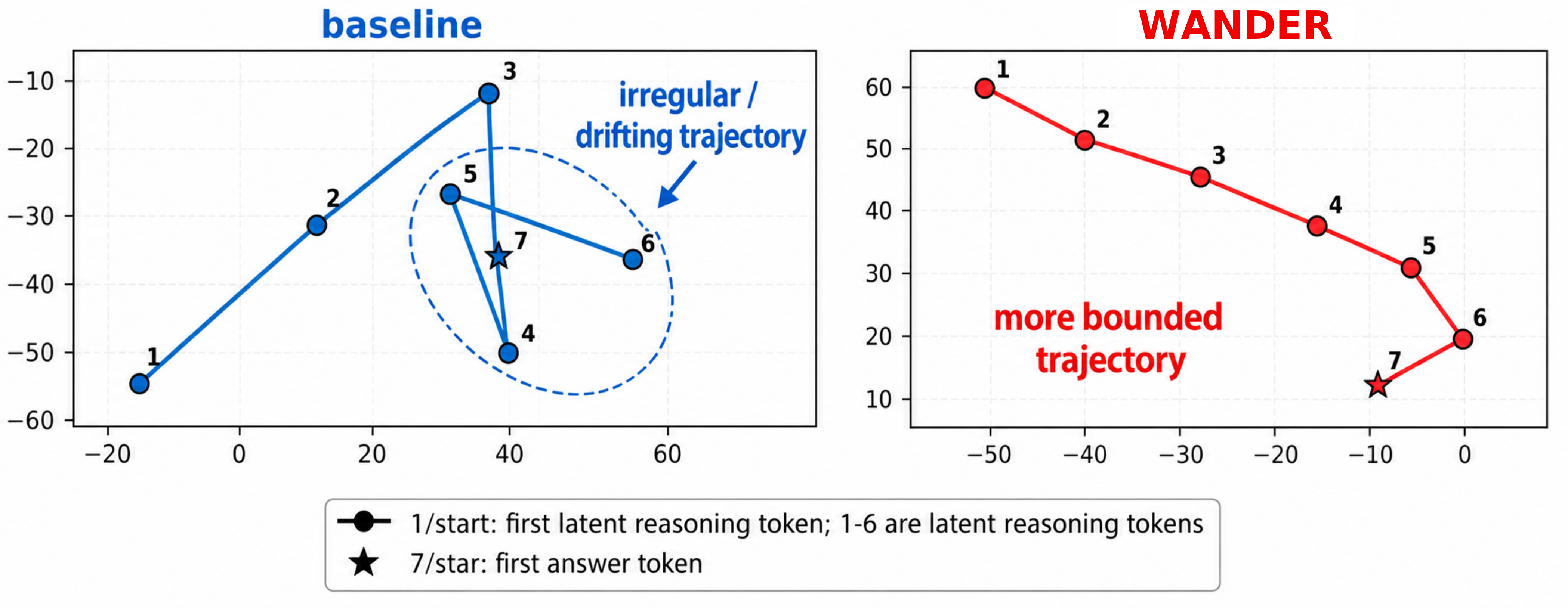}
    \small \textbf{(b)} CommonsenseQA.
  \end{minipage}
  \caption{Visualization of representative latent reasoning trajectories projected with t-SNE.
  Unconstrained implicit reasoning often exhibits irregular or drifting trajectories, whereas WANDER produces more bounded trajectories around a sample-specific centroid.}
  \label{fig:trajectories}
\end{figure}

To address these inefficiencies, recent work has shifted toward \emph{implicit reasoning}~\cite{2025_arXiv_Survey_Implicit-Reasoning-in-Large-Language-Models=A-Comprehensive-Survey}, where models perform multi-step computation in continuous latent space and emit only the final answer, thereby decoupling reasoning depth from text length. Representative methods include \textsc{Coconut}~\cite{2025_ICLR-Workshop_Coconut_Traning-Large-Language-Models-to-Reason-in-a-Continuous-Latent-Space}, which iteratively feeds back hidden states as continuous thought tokens, and \textsc{CODI}~\cite{2025_arXiv_CODI_CODI=Compressing-Chain-of-thought-into-Continuous-Space-via-Self-distillation}, which compresses explicit CoT into latent space via self-distillation that aligns hidden states at a designated token. These approaches demonstrate that latent trajectories can serve as compact carriers of multi-step reasoning, enabling more favorable efficiency-accuracy trade-offs than language-only reasoning.

 \textbf{Research Gap.} Despite promising results, a critical challenge has emerged: \emph{stability and control of latent trajectories under scaling}. While longer implicit chains intuitively provide more \texttt{thinking budget}, increasing the number of latent tokens can make the reasoning process harder to control~\citep{chen2025reasoning}. In our \textsc{SIM-CoT} training-budget sweep, GSM8K accuracy decreases from 53.2\% to 47.5\% as the budget grows from 6 to 32 latent tokens. Since inference relies on recursively generated latent states rather than explicit intermediate text, each state can influence subsequent updates. Small deviations may accumulate across steps. The resulting latent trajectory can become diffuse and less controlled, causing reasoning to drift off course and harming accuracy~\cite{2025_arXiv_SIM-CoT_SIM-CoT=Supervised-Implicit-Chain-of-Thought,zhang2025softthinking}. Existing solutions predominantly rely on external mechanisms: \textsc{SIM-CoT}~\cite{2025_arXiv_SIM-CoT_SIM-CoT=Supervised-Implicit-Chain-of-Thought} introduces step-level supervision through auxiliary decoders that align each latent token with explicit reasoning steps; \textsc{SemCoT}~\cite{he2025semcot} enforces semantic alignment via contrastive objectives; and \textsc{SoftCoT++}~\cite{2025_arXiv_SoftCoT++_SoftCoT++=Test-Time-Scaling-with-Soft-Chain-of-Thought-Reasoning} promotes diversity through contrastive separation. While these methods improve stability, they require additional supervision signals, auxiliary modules, or task-specific alignment objectives.

We pursue trajectory-level regularization as a complement to these learning objectives. The representative t-SNE projections in Figure~\ref{fig:trajectories} illustrate irregular or drifting trajectories in unconstrained latent reasoning. Since intermediate computation involves changes in latent representations, a useful geometric constraint should accommodate state variation while targeting excessive deviations. This motivates a selective penalty that becomes active only when deviations exceed a tolerated range. We therefore ask: can such trajectory-level control stabilize latent reasoning trajectories and improve reasoning performance at longer latent-token budgets?

\textbf{The Proposed Method.}
In this paper, we propose \textsc{WANDER}, a lightweight framework that mitigates latent drift through a centripetal regularization objective. Our key insight is to treat the sequence of implicit tokens as a dynamic trajectory in continuous space and impose a \emph{centripetal constraint} that penalizes large deviations of reasoning states from a trajectory centroid. Specifically, we define the centroid as the Fr\'echet mean of the latent tokens, which serves as a sample-specific geometric anchor summarizing the latent trajectory. Then, we introduce a centripetal hinge loss that penalizes only radial excess beyond a predefined radius from this centroid. This soft training-time penalty provides a centripetal bias against excessive excursions while assigning zero individual hinge cost to states within the radius. Its zero-loss configurations can therefore contain distinct latent states; the objective does not require all states to converge to the centroid.

\textbf{Novelty.} Unlike prior methods that require auxiliary decoders~\cite{2025_arXiv_SIM-CoT_SIM-CoT=Supervised-Implicit-Chain-of-Thought}, semantic alignment modules~\cite{he2025semcot}, or contrastive objectives~\cite{2025_arXiv_SoftCoT++_SoftCoT++=Test-Time-Scaling-with-Soft-Chain-of-Thought-Reasoning}, \textsc{WANDER} operates purely through geometric regularization during training and introduces zero overhead at inference time. The method is plug-and-play and can be seamlessly integrated into existing implicit reasoning frameworks such as \textsc{CODI} and \textsc{SIM-CoT}. By shaping the geometry of latent trajectories, \textsc{WANDER} is able to: (i) mitigate excessive latent drift by penalizing large deviations from a sample-specific trajectory centroid, (ii) allow state variation within the predefined radius without an individual hinge penalty, and (iii) improve the scaling behavior of implicit-token reasoning under larger latent-token budgets.

Extensive experiments on reasoning benchmarks show performance gains across multiple baselines at matched latent-token budgets, with particularly pronounced gains in longer-chain settings. At six latent tokens, the means over three evaluations improve on all four mathematical benchmarks for both \textsc{CODI} and \textsc{SIM-CoT}. Their four-task average accuracies increase by 0.62 and 1.15 percentage points, respectively. In separate training-budget experiments with 32 latent tokens, \textsc{SIM-CoT} + \textsc{WANDER} achieves 57.2\% accuracy, compared with 47.5\% for the unregularized configuration. The training-budget sweep and the three-evaluation summary assess different configurations and provide complementary evidence about the effect of WANDER. Our main contributions are:

\begin{itemize}
    \item \textbf{Geometric regularization framework.} We introduce a geometry-driven perspective on implicit-token reasoning and propose \textsc{WANDER}, a centripetal regularization framework that stabilizes latent trajectories through intrinsic geometric constraints.
    \item \textbf{Stable scaling without supervision.} We demonstrate that \textsc{WANDER} improves the stability of implicit-token scaling, mitigating excessive drift under longer latent budgets without requiring auxiliary supervision or external alignment modules.
    \item \textbf{Plug-and-play with zero inference overhead.} We show that \textsc{WANDER} is compatible with existing implicit reasoning paradigms and adds no inference-time computation beyond the underlying framework.

\end{itemize}

\begin{figure*}[!t]
    \centering
    \includegraphics[width=0.24\linewidth]{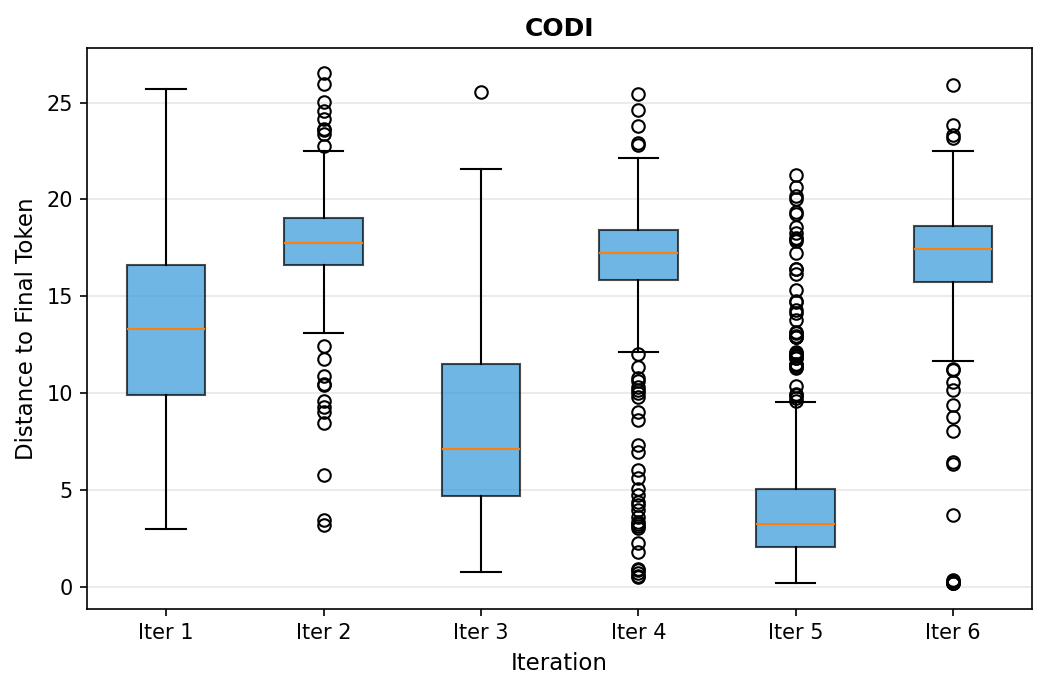}
    \includegraphics[width=0.24\linewidth]{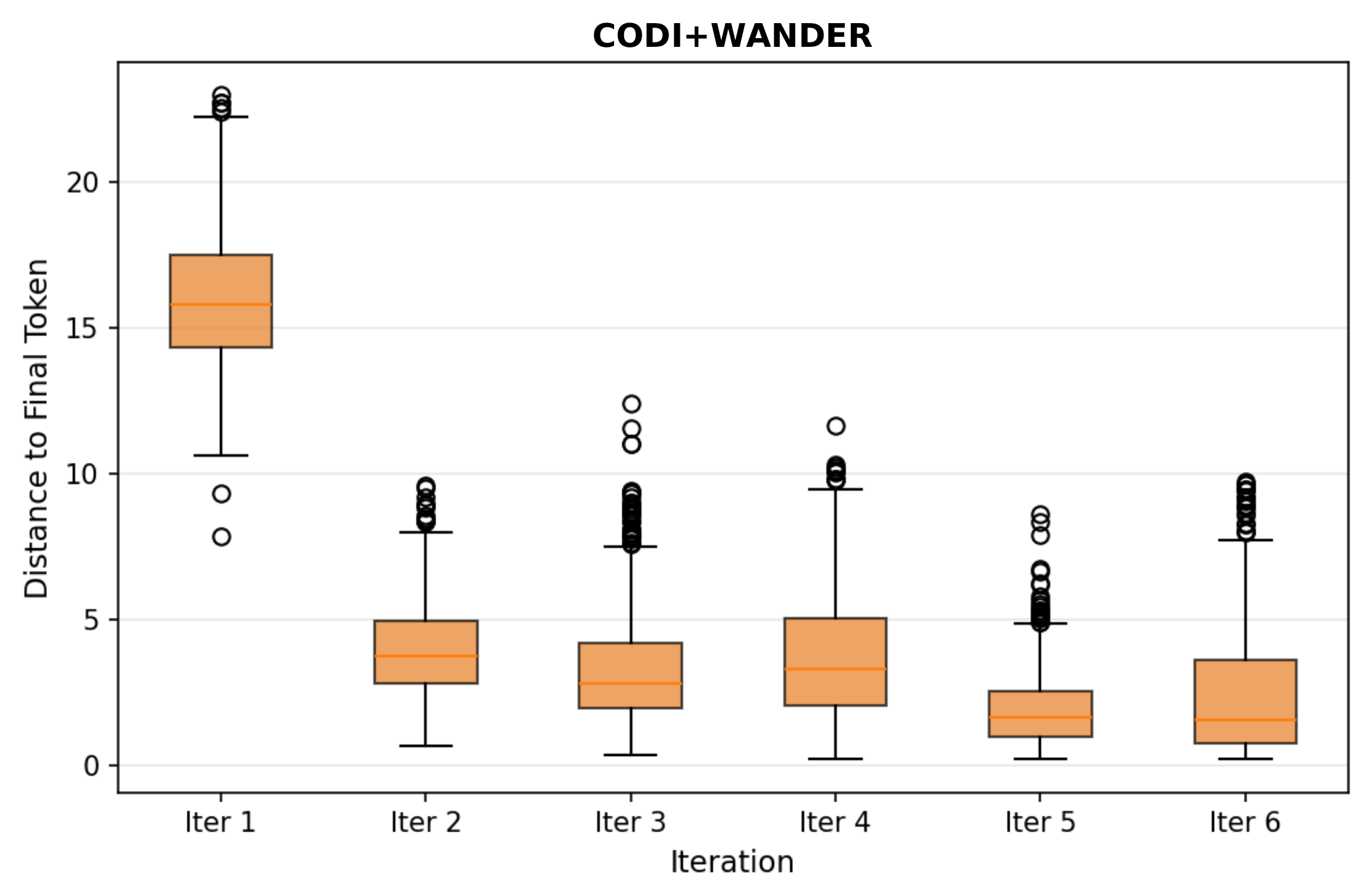}
    \includegraphics[width=0.24\linewidth]{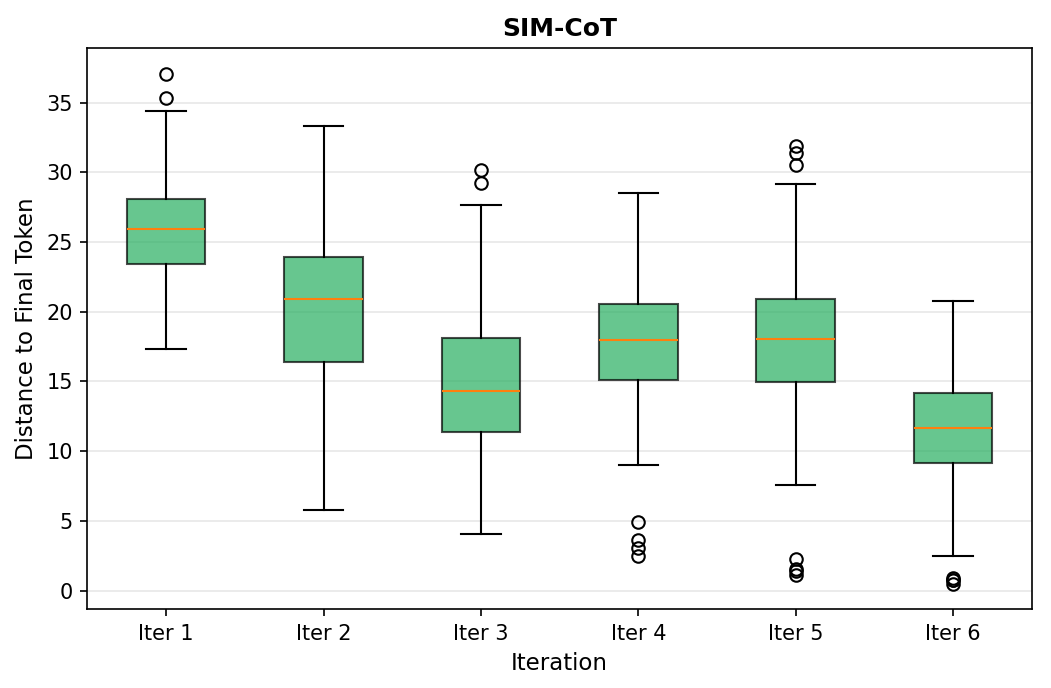}
    \includegraphics[width=0.24\linewidth]{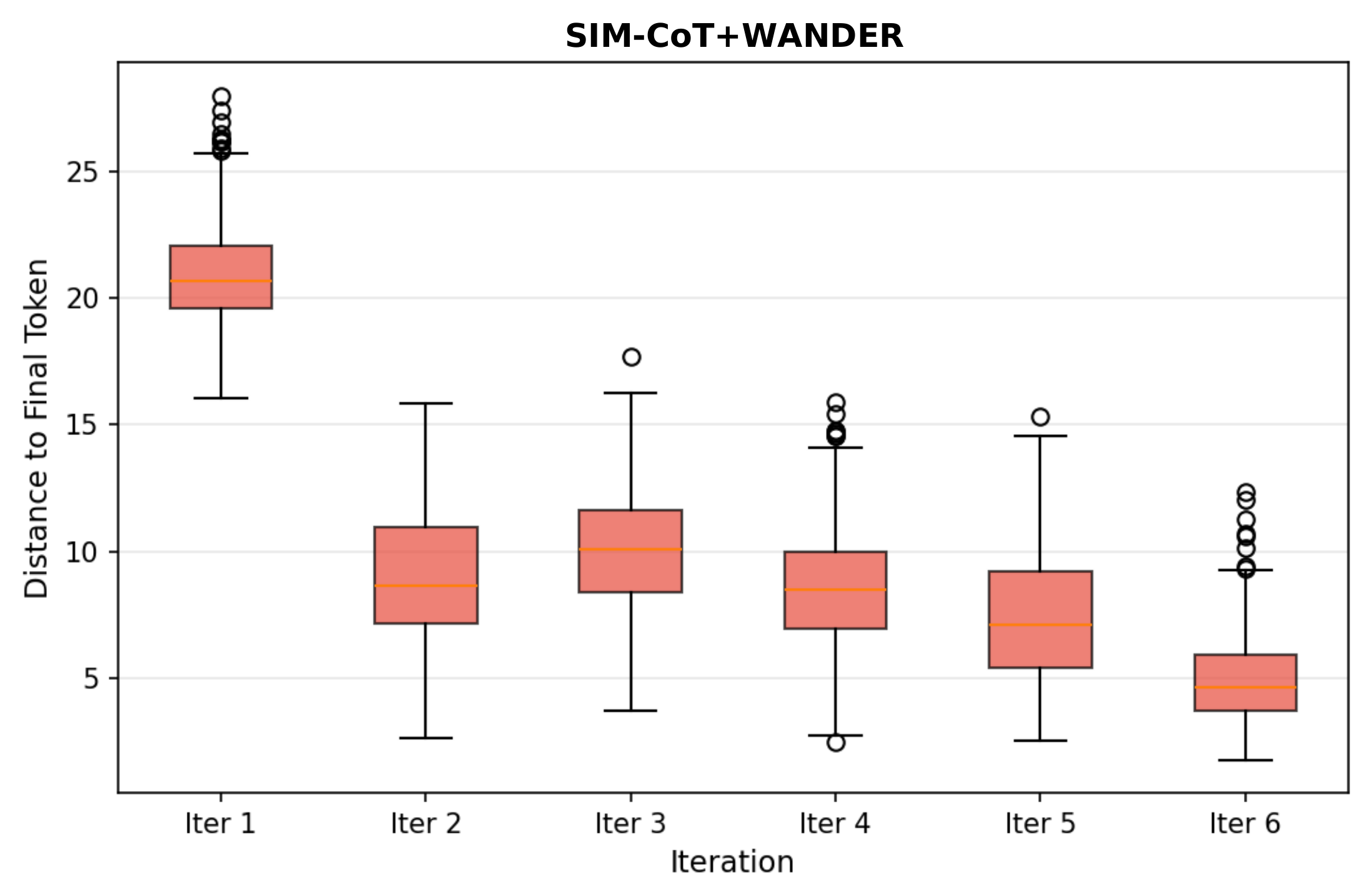}
    
    \caption{\textbf{Distribution of distances to the final latent token.}
    Boxplots of $d_t=\|\mathbf{z}_t-\mathbf{z}_T\|_2$ for $t\in\{1,\dots,6\}$
    WANDER consistently shifts the distributions downward and typically tightens interquartile ranges (smaller variance), indicating faster and more reliable convergence toward the final reasoning state.}
    \label{fig:appendix-dist-box}
\end{figure*}

%% file: sections/sec-2_Related-Work.tex
\section{Related Work}
\label{sec:Related-Work}

\noindent\textbf{Reasoning paradigms: from explicit to implicit.} Chain-of-Thought (CoT) prompting has established that verbalizing intermediate steps significantly enhances LLM reasoning \citep{2022_NeurIPS_CoT_Chain-of-thought-Prompting-Elicits-Reasoning-in-Large-Language-Models}. This has evolved into test-time scaling (TTS) strategies, such as self-consistency \citep{wang2022Self} and search-based deliberation (e.g., Tree-of-Thoughts) \citep{yaoTree}. However, explicit CoT is often compute-inefficient due to linguistic redundancy \citep{kojima2022large, merrill2023expressive, lyu2023faithful,song2025reasoningpathcompression}.
Recent studies further explore latent or silent reasoning that unfolds without emitting textual traces,
including curriculum distillation \citep{2024_arxiv_icot_From-explicit-cot-to-implicit-cot=Learning-to-internalize-cot-step-by-step}, latent pondering \citep{cheng2024compressed},
loop-based computation \citep{dehghani2018universal}, continuous concept-space reasoning \citep{zhang2025softthinking}, and broader latent-reasoning surveys \citep{zhu2025latentreasoningsurvey,2025_arXiv_Survey_Implicit-Reasoning-in-Large-Language-Models=A-Comprehensive-Survey}. Consequently, recent work has shifted toward \emph{implicit reasoning} in latent space. \textbf{COCONUT} \citep{2025_ICLR-Workshop_Coconut_Traning-Large-Language-Models-to-Reason-in-a-Continuous-Latent-Space} introduced the "Chain of Continuous Thought" by feeding hidden states back as embeddings, while \textbf{CODI} \citep{2025_arXiv_CODI_CODI=Compressing-Chain-of-thought-into-Continuous-Space-via-Self-distillation} uses self-distillation to compress explicit chains into continuous representations. \textbf{Ouro} \citep{zhu2025ouro} further explores this via looped architectures. While efficient, these approaches can exhibit unstable latent trajectories as the reasoning budget increases.

\noindent\textbf{Stability and supervision in latent reasoning.} A primary challenge in implicit CoT is maintaining representational integrity over long horizons. \textbf{SIM-CoT} \citep{2025_arXiv_SIM-CoT_SIM-CoT=Supervised-Implicit-Chain-of-Thought} identifies that latent states tend to become homogeneous (representation collapse) and proposes step-level supervision via auxiliary decoders to preserve semantic diversity. Similarly, \textbf{SemCoT} \citep{he2025semcot} and \textbf{SoftCoT++} \citep{2025_arXiv_SoftCoT_SoftCoT=Soft-Chain-of-thought-for-Efficient-Reasoning-with-LLMs, 2025_arXiv_SoftCoT++_SoftCoT++=Test-Time-Scaling-with-Soft-Chain-of-Thought-Reasoning} utilize semantic alignment or contrastive diversity to stabilize latent thoughts. Related work distills deliberative outputs into direct responses \citep{yu2024distilling} or optimizes reasoning through self-rewarding \citep{chen2024language}. Other approaches investigate parallel exploration with continuous thoughts \citep{gozeten2025continuous}, semantic compression of reasoning chains \citep{liu2024expediting}, and adaptive reasoning with synthetic continuous thoughts \citep{wang2025synadapt}. Our work, by contrast, seeks an intrinsic geometric solution that regularizes the trajectory's evolution to control excessive drift, without requiring additional auxiliary decoding or text-based alignment.

\noindent\textbf{Geometric priors and adaptive control.} The use of geometric constraints to shape representation space has a long history~\citep{verma2019manifold,ranjan2017l2}, such as \textbf{Center Loss} for enforcing intra-class compactness \citep{wen2016centerloss}. In inference-time scaling, methods like \textbf{SeerSC} \citep{ji2025seersc} and \textbf{SRGen} \citep{mu2025srgen} use uncertainty signals (e.g., entropy) to calibrate computation. Similar signal-guided or adaptive control mechanisms have been studied to regulate test-time reasoning behavior and computation allocation~\citep{ma2025cot, hu2025slot,fang2025thinkless}. However, these do not directly regularize the geometry of latent trajectories. Building on studies of latent instability \citep{2025_arXiv_SIM-CoT_SIM-CoT=Supervised-Implicit-Chain-of-Thought}, our work introduces \textbf{WANDER}, a training-time \emph{centripetal geometric regularizer}. It retains existing distillation or reasoning-step supervision and requires no additional step labels or auxiliary decoders. By penalizing radial deviations only beyond a prescribed radius around a sample-specific centroid, WANDER accommodates within-radius variation while targeting excessive drift to stabilize long-horizon reasoning.

%% file: sections/sec-3_Method.tex
\section{Methodology}

\begin{figure*}[!t]
  \centering
  \includegraphics[width=0.90\textwidth]{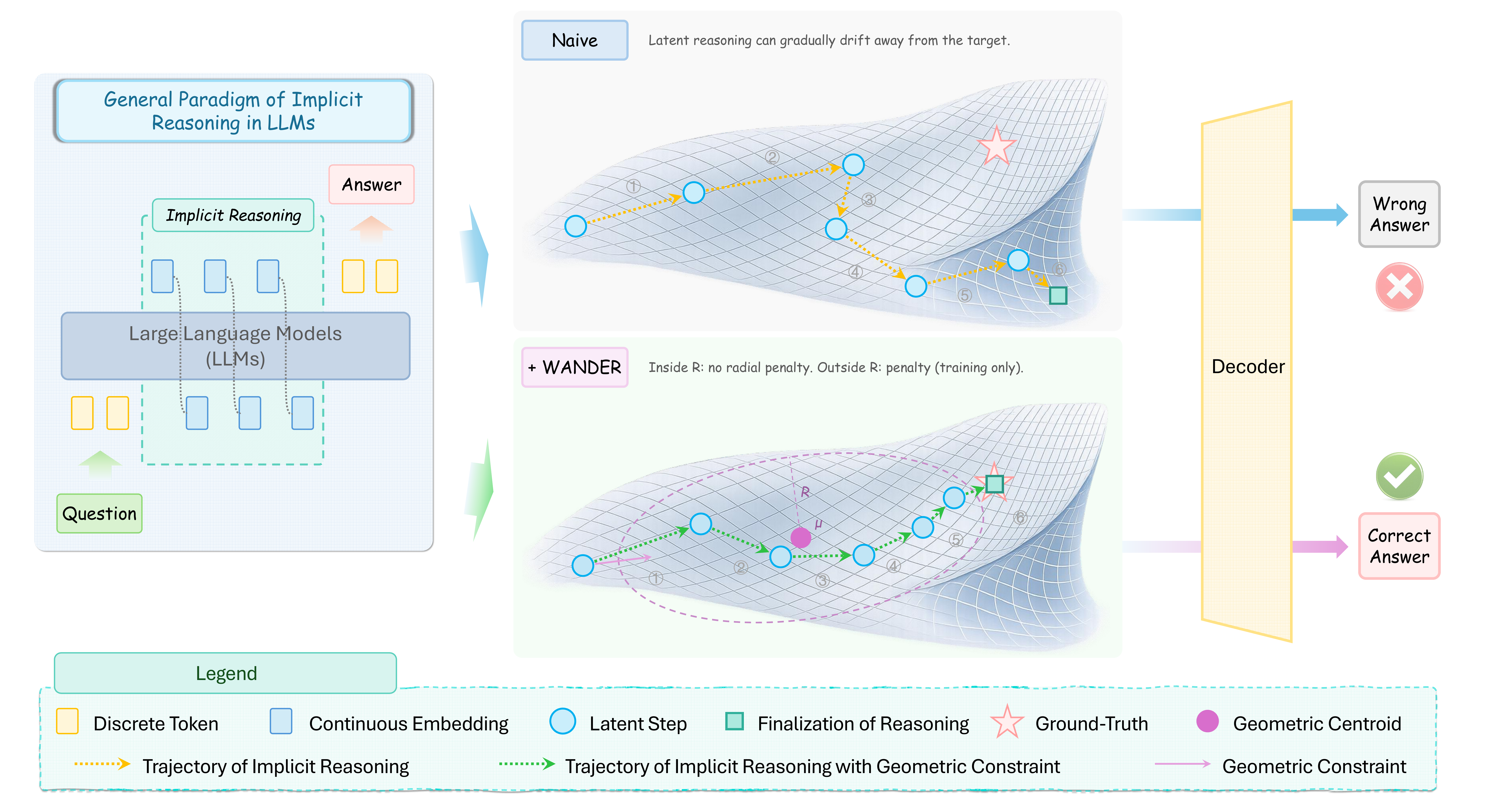}
  \caption{Geometric interpretation of implicit reasoning trajectories in latent space.
    The left panel shows implicit reasoning in LLMs as \emph{general latent state transitions}, while the right panel contrasts unconstrained trajectories (top), associated with erroneous outcomes, with geometry-regularized trajectories guided by a per-sample centroid (bottom), associated with more stable predictions. States within radius $R$ incur zero individual hinge cost; outside states activate a soft centripetal penalty during training.}
  \label{fig:framework}
\end{figure*}

We introduce WANDER, a lightweight training-time regularizer for stabilizing implicit reasoning trajectories.
The method treats the sequence of latent reasoning tokens produced for each input as a sample-specific trajectory and applies a hinge-style trust-region penalty around its trajectory centroid.
It targets radial excess, the portion of a state's distance from this centroid beyond a prescribed radius, to regulate large excursions in the states fed into subsequent computation.

\subsection{Latent Reasoning as a Trajectory}

Let a causal language model be parameterized by $\theta$, with token embedding function $e(\cdot)\in\mathbb{R}^{D}$. Given an input sequence $x=(x_1,\ldots,x_n)$, we denote its embedded prefix as $U^{(0)}=[e(x_1),\ldots,e(x_n)]$. Following latent-token reasoning paradigms, the model performs $T$ implicit reasoning steps before decoding the final answer. At each step $t$, the next latent token is obtained from the last-position hidden representation and appended back to the prefix:
\begin{equation}
    z_t = H_{\theta}(U^{(t-1)})\in\mathbb{R}^{D},
    \qquad
    U^{(t)} = U^{(t-1)} \oplus z_t,
    \quad t=1,\ldots,T ,
    \label{eq:latent_update}
\end{equation}
where $H_{\theta}(\cdot)$ denotes the last-position hidden representation and $\oplus$ denotes sequence concatenation. This recursive process induces a sample-specific latent reasoning trajectory $Z=\{z_t\}_{t=1}^{T}$.
Each appended state therefore participates in the context for later latent updates and final answer generation, connecting the geometry of the trajectory to the computation performed along it.

To summarize this trajectory, we define its centroid using the Fr\'echet mean. For a metric space $(\mathcal{M},d)$, the trajectory centroid is
\begin{equation}
    \mu
    =
    \arg\min_{m\in\mathcal{M}}
    \frac{1}{T}\sum_{t=1}^{T}d^2(z_t,m).
    \label{eq:frechet_mean}
\end{equation}
In our main experiments, latent states lie in Euclidean space, where this reduces to the arithmetic mean $\mu=\frac{1}{T}\sum_{t=1}^{T}z_t$. We use $\mu$ as a sample-specific geometric anchor for the latent trajectory.

\subsection{WANDER: Hinge Trust-Region Regularization}

Scaling the number of latent tokens expands the available computation for implicit reasoning, but also increases the risk of unstable trajectory evolution~\citep{chen2025reasoning}.
Because later updates reuse earlier latent states, large excursions can influence computation beyond the step at which they arise.
WANDER applies a sample-specific geometric penalty to these excursions. For each latent token \(z_t\), we define its radial deviation and radial excess as
\begin{equation}
    r_t=\|z_t-\mu\|_2,
    \qquad
    \rho_t=(r_t-R)_+=\max(0,r_t-R),
    \quad R>0.
    \label{eq:radial_excess}
\end{equation}
The training penalty averages this excess over the trajectory:
\begin{equation}
    \mathcal{L}_{\mathrm{WANDER}}
    =
    \frac{1}{T}\sum_{t=1}^{T}\rho_t
    =
    \frac{1}{T}\sum_{t=1}^{T}\max(0,r_t-R).
    \label{eq:sircl_loss}
\end{equation}

The hinge formulation is the central design choice.
The radius \(R\) specifies the range of radial variation that incurs zero cost; beyond it, each additional unit of distance contributes linearly to the penalty.
States satisfying \(r_t\le R\) have zero individual hinge terms, allowing multiple configurations within the radius to attain the same regularization cost.
Holding the centroid fixed for geometric interpretation, the negative gradient of an active term points toward \(\mu\), providing a centripetal bias that reduces radial excess.

The objective's zero-loss configurations are not restricted to a single point: whenever all states satisfy \(r_t\le R\), the entire regularization loss is zero even if the states remain distinct.
Because \(\mu\) is computed from each sample's own trajectory, it serves as an adaptive geometric reference, without prescribing a common endpoint that every state must reach.
WANDER thus discourages excessive excursions through a soft training-time penalty; it neither projects states into the region nor guarantees that every state will lie within the radius.

Let \(\mathcal{L}_{\mathrm{base}}\) denote the complete training objective of the underlying implicit reasoning framework, including answer-token prediction and any distillation or reasoning-step supervision used by that framework.
We train the model with
\begin{equation}
    \mathcal{L}_{\mathrm{total}}
    =
    \mathcal{L}_{\mathrm{base}}
    +
    \lambda\mathcal{L}_{\mathrm{WANDER}},
    \label{eq:total_loss}
\end{equation}
where \(\lambda\ge0\) controls the contribution of geometric regularization.
Thus, \(R\) determines which radial deviations incur cost, while \(\lambda\) weights that cost relative to the base learning signals.

During training, the model first generates the latent trajectory \(Z=\{z_1,\ldots,z_T\}\) following the original implicit reasoning procedure.
WANDER then computes the trajectory centroid, evaluates the hinge trust-region loss, and adds it to the base objective.
Computing the centroid and radial distances requires \(O(TD)\) arithmetic operations.
The regularizer acts on the latent reasoning phase and requires no additional reasoning-step labels or auxiliary decoder beyond those used by the base configuration.
At inference time, WANDER is inactive: the model follows the same latent-token generation and answer-decoding procedure as the underlying baseline at the same budget, with no additional inference computation from the regularizer.

\input{tabs/main-result-1}
\input{figs/training_latent_scaling}

\subsection{Theoretical Perspective: Radial Excess and Recurrent Influence}
\label{sec:theory}

We characterize the penalty's geometric target and then relate radial excess to its influence on subsequent computation.
These two views connect the distribution of deviations to the recursive reuse of latent states.

\paragraph{Radial excess as an integrated tail.}
The loss equals the area under the empirical excess-tail curve:
\begin{equation}
    \mathcal{L}_{\mathrm{WANDER}}
    =\int_0^\infty
    \frac{1}{T}\sum_{t=1}^{T}\mathbf{1}\{r_t>R+s\}\,\mathrm{d}s.
    \label{eq:sircl_tail}
\end{equation}
Each state contributes to this area for exactly the amount by which its distance exceeds \(R\).
The objective therefore accounts for both the frequency of outlying states and the magnitude of their excess.
At any threshold \(\delta>0\), Markov's inequality further gives
\begin{equation}
    \frac{1}{T}\left|\left\{t:r_t>R+\delta\right\}\right|
    \le \frac{\mathcal{L}_{\mathrm{WANDER}}}{\delta}
    \le \frac{\epsilon}{\delta},
    \quad \text{if }\mathcal{L}_{\mathrm{WANDER}}\le\epsilon.
    \label{eq:tail_bound}
\end{equation}
Thus, the average excess also bounds the fraction of states extending more than \(\delta\) beyond the radius.

\paragraph{Recurrent influence of radial excess.}
Fix the model parameters, input, latent budget, and deterministic evaluation procedure.
Using the original trajectory's centroid \(\mu\) throughout, define \(C_{\mu,R}\) to leave states inside the radius unchanged and move outside states radially onto its boundary.
The resulting displacement satisfies \(\|z_t-C_{\mu,R}(z_t)\|_2=\rho_t\).
Let \(o_{\mathrm{original}},o_{\mathrm{reference}}\in\mathbb{R}^{V}\) denote next-answer-token logits from ordinary feedback and from this clipping operation applied at every latent step, respectively; both use the same fixed answer prefix when evaluating later answer positions.

For each step \(t\), consider two hybrid computations sharing the original prefix through step \(t-1\), then feeding back \(z_t\) or \(C_{\mu,R}(z_t)\) and recomputing all subsequent states with clipped feedback.
Assume the remaining computation has a finite local Lipschitz constant \(w_t\), from the Euclidean state norm to the infinity norm of the logits, on the segment between these two feedback states.
The constant \(w_t\) captures sensitivity through both the remaining latent updates and answer decoding.

These successive comparisons yield
\begin{equation}
    \|o_{\mathrm{original}}-o_{\mathrm{reference}}\|_\infty
    \le \sum_{t=1}^{T}w_t\rho_t.
    \label{eq:radial_output_bound}
\end{equation}
The sum separates each excursion's amplitude from its downstream sensitivity.
WANDER regulates the average radial excess, while recursive computation exposes the output to excursions across the entire chain.
At a fixed average excess, a longer chain carries a larger total excess, whose contribution is weighted by the sensitivity at each step.
This relationship motivates controlling radial excess as latent budgets grow, alongside the base objective that trains the model to produce correct answers.
Appendix~\ref{app:theory} provides the formal hybrid construction and the derivations of both the tail characterization and the recurrent bound.

%% file: tabs/main-result-1.tex
\begin{table*}[!t]
\centering
\ifdefined\XeTeXversion\fontencoding{TU}\selectfont\fi
\normalsize
\renewcommand{\arraystretch}{1.3}
\setlength{\tabcolsep}{16pt}
\newcommand{\sirclMeanSD}[2]{#1{\footnotesize\,\textpm\,#2}}
\newsavebox{\sirclMainTableBox}
\sbox{\sirclMainTableBox}{%
\scalebox{0.85}{%
\begin{tabular}{lcccccc}
\toprule
 & \multicolumn{2}{c}{\textbf{In-domain}} & \multicolumn{3}{c}{\textbf{Out-of-domain}} & \multirow{2}{*}{\textbf{AVG}} \\
\cmidrule(lr){2-3}\cmidrule(lr){4-6}
Method & \textbf{GSM8K} & \textbf{CommonsenseQA} & \textbf{SVAMP} & \textbf{GSM-Hard} & \textbf{ASDiv} & \\
\midrule
No-CoT & 39.1 & 70.2 & 55.5 & 10.8 & 59.0 & 41.1 \\
CoT-SFT & 60.8 & 62.8 & 64.0 & 14.1 & 66.7 & 51.4 \\
\midrule
CODI~\citep{2025_arXiv_CODI_CODI=Compressing-Chain-of-thought-into-Continuous-Space-via-Self-distillation} & \sirclMeanSD{53.9}{0.8} & \sirclMeanSD{71.1}{0.2} & \sirclMeanSD{62.0}{0.9} & \sirclMeanSD{12.4}{0.3} & \sirclMeanSD{65.1}{0.8} & \sirclMeanSD{48.4}{0.3} \\
\rowcolor{lightorange}
CODI + WANDER & \sirclMeanSD{\textbf{55.0}}{0.9} & \sirclMeanSD{\textbf{71.4}}{0.1} & \sirclMeanSD{\textbf{62.3}}{0.6} & \sirclMeanSD{\textbf{12.8}}{0.5} & \sirclMeanSD{\textbf{65.7}}{0.6} & \sirclMeanSD{\textbf{49.0}}{0.2} \\
$\Delta$ (pp) & +1.2 & +0.2 & +0.3 & +0.4 & +0.6 & +0.6 \\
\addlinespace[3pt]
SIM-CoT~\citep{2025_arXiv_SIM-CoT_SIM-CoT=Supervised-Implicit-Chain-of-Thought} & \sirclMeanSD{54.2}{1.0} & \sirclMeanSD{70.0}{0.2} & \sirclMeanSD{61.8}{1.0} & \sirclMeanSD{12.5}{0.2} & \sirclMeanSD{65.7}{0.2} & \sirclMeanSD{48.6}{0.5} \\
\rowcolor{lightorange}
SIM-CoT + WANDER & \sirclMeanSD{\textbf{55.5}}{1.0} & \sirclMeanSD{\textbf{70.4}}{0.2} & \sirclMeanSD{\textbf{63.8}}{0.3} & \sirclMeanSD{\textbf{12.8}}{0.1} & \sirclMeanSD{\textbf{66.8}}{0.2} & \sirclMeanSD{\textbf{49.7}}{0.3} \\
$\Delta$ (pp) & +1.2 & +0.4 & +2.0 & +0.3 & +1.1 & +1.2 \\
\bottomrule
\end{tabular}%
}%
}
\begin{minipage}{\wd\sirclMainTableBox}
\caption{Accuracy (\%) at six latent tokens. Implicit results are mean $\pm$ sample SD across three evaluations; explicit/direct-answer references remain single-evaluation results.}
\label{tab:main-result-1-transposed-row}
\usebox{\sirclMainTableBox}
\par\vspace{2pt}
\footnotesize
AVG averages the four mathematical tasks within each evaluation (excluding CommonsenseQA); implicit-model rows report its mean and sample SD across three evaluations. Values are displayed to one decimal. $\Delta$: percentage-point gain computed before rounding; bold: higher accuracy within each implicit pair. CommonsenseQA uses separate CommonsenseQA-CoT training.
\end{minipage}
\end{table*}

%% file: figs/training_latent_scaling.tex
\begin{figure*}[!t]
  \centering
  \setlength{\abovecaptionskip}{2pt}
  \begin{minipage}[t]{0.235\textwidth}
    \centering
    \includegraphics[width=\linewidth,trim={4pt 2pt 4pt 2pt},clip]{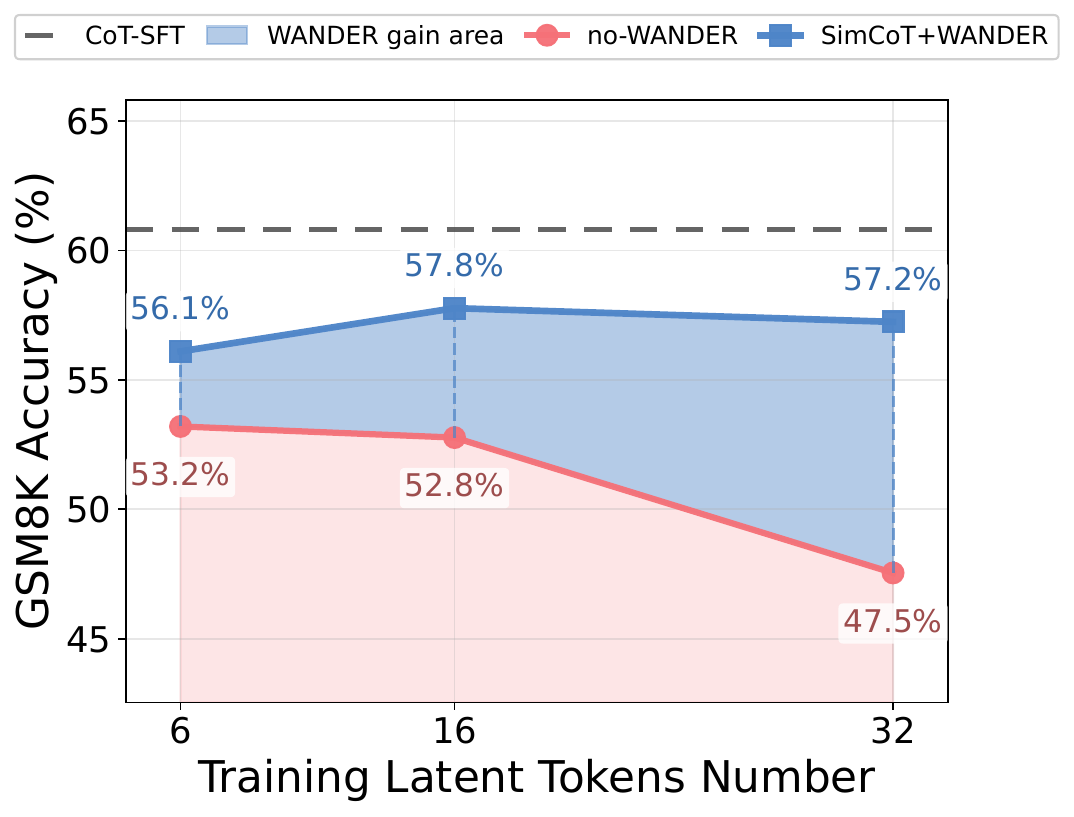}
    \par\scriptsize \textbf{(a)} GSM8K.
  \end{minipage}
  \hfill
  \begin{minipage}[t]{0.235\textwidth}
    \centering
    \includegraphics[width=\linewidth,trim={4pt 2pt 4pt 2pt},clip]{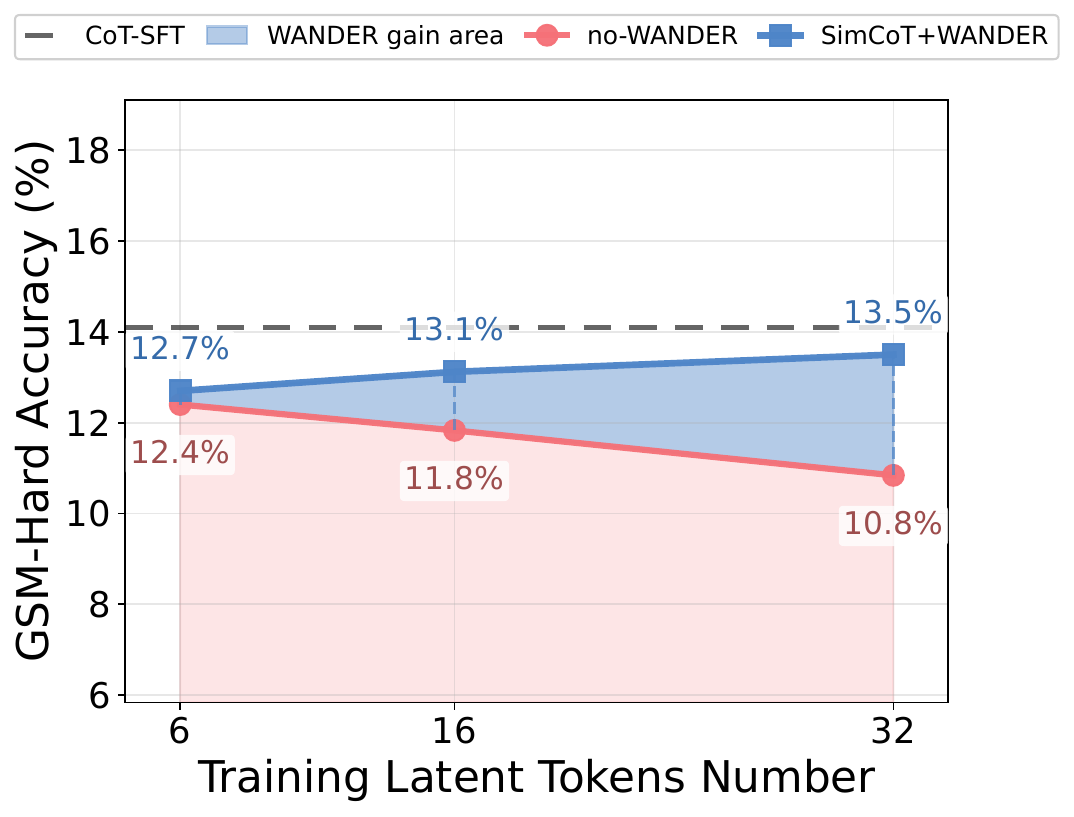}
    \par\scriptsize \textbf{(b)} GSM-Hard.
  \end{minipage}
  \hfill
  \begin{minipage}[t]{0.235\textwidth}
    \centering
    \includegraphics[width=\linewidth,trim={4pt 2pt 4pt 2pt},clip]{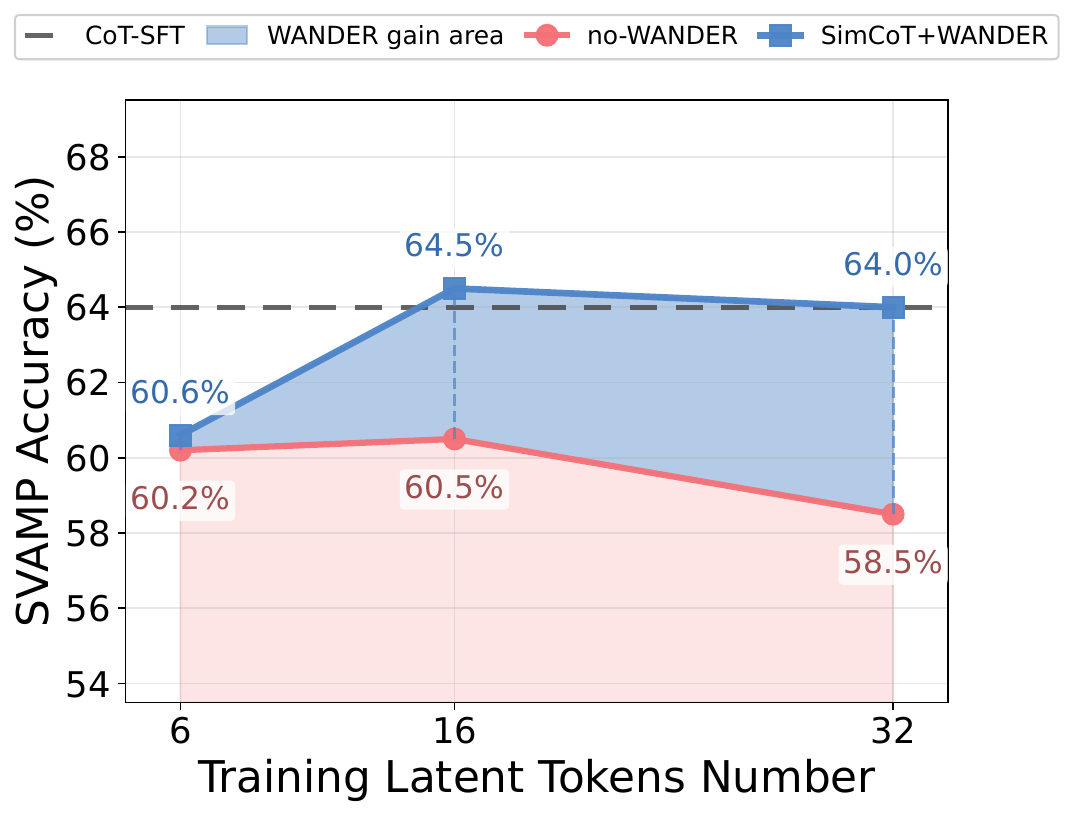}
    \par\scriptsize \textbf{(c)} SVAMP.
  \end{minipage}
  \hfill
  \begin{minipage}[t]{0.235\textwidth}
    \centering
    \includegraphics[width=\linewidth,trim={4pt 2pt 4pt 2pt},clip]{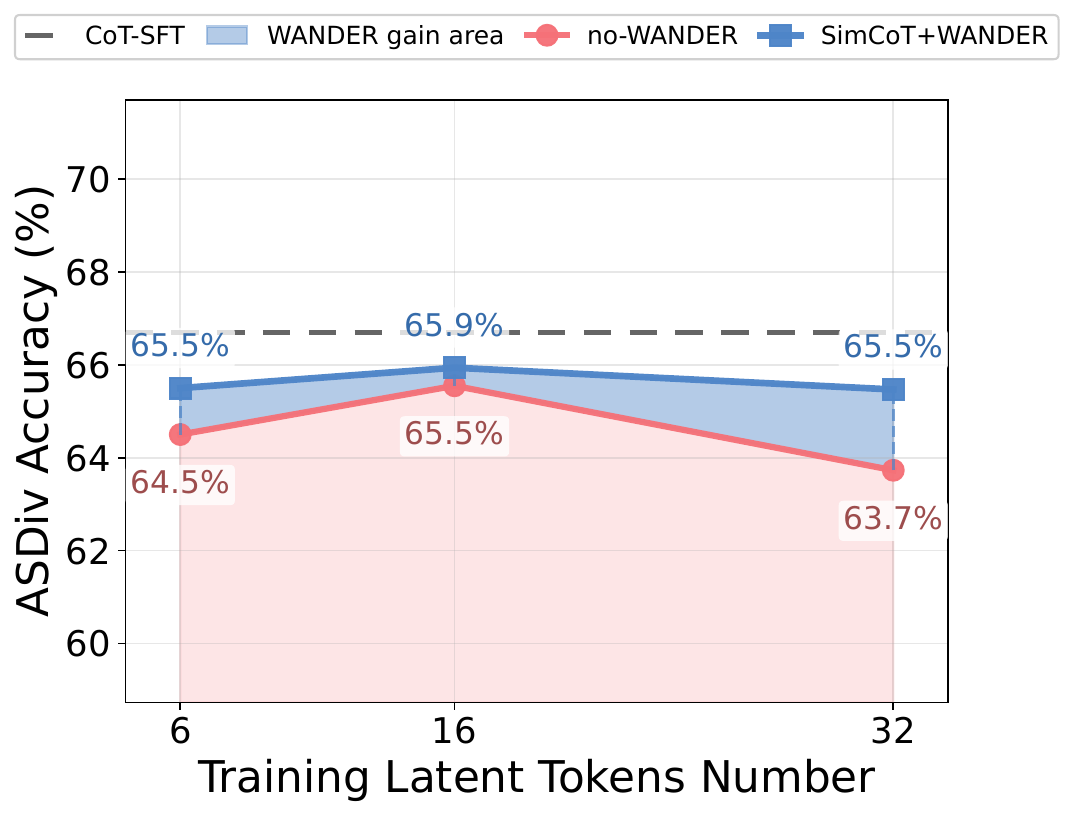}
    \par\scriptsize \textbf{(d)} ASDiv.
  \end{minipage}
  \caption{\textbf{Training-time latent-token scaling.}
  We vary the training latent-token budget $T$ under matched SIM-CoT settings across GSM8K, GSM-Hard, SVAMP, and ASDiv.}
  \label{fig:training_latent_token_scaling}
\end{figure*}

%% file: sections/sec-4_Experiment.tex
\section{Experiments}
\label{sec:Experiment}

\subsection{Experimental Setup}
\label{sec:exp_setup}

\textbf{Data and evaluation.}
We train mathematical and commonsense reasoning models separately on GSM8K-Aug~\citep{deng2023implicit_gsm8k} and CommonsenseQA-CoT~\citep{2025_arXiv_CODI_CODI=Compressing-Chain-of-thought-into-Continuous-Space-via-Self-distillation}.
These datasets contain approximately 386K examples after GPT-4 augmentation and 8.2K multiple-choice examples with correctness-filtered GPT-4o-mini rationales, respectively.
Mathematical annotations retain structured expressions after removing surrounding prose; commonsense annotations retain natural-language rationales.
We report answer accuracy on GSM8K (in-domain), SVAMP~\citep{patel2021nlp}, GSM-Hard~\citep{gao2023pal}, and ASDiv~\citep{miao2020asdiv} (mathematical transfer), and the held-out CommonsenseQA validation split.
Dataset statistics and examples appear in Appendix~\ref{sec:datasets}.

\textbf{Baselines.}
We compare CoT-SFT, which generates explicit rationales, No-CoT-SFT, which predicts answers directly, and two implicit baselines.
CODI~\citep{2025_arXiv_CODI_CODI=Compressing-Chain-of-thought-into-Continuous-Space-via-Self-distillation} jointly trains explicit teacher and implicit student tasks in one model using answer-position self-distillation, without per-latent targets.
SIM-CoT~\citep{2025_arXiv_SIM-CoT_SIM-CoT=Supervised-Implicit-Chain-of-Thought} uses an auxiliary decoder for step-level supervision, removed at inference.
WANDER retains each baseline's complete training objective, including its supervision, and adds the trajectory penalty in Eq.~\ref{eq:total_loss} on the student's latent states.
It introduces no additional inference steps or intermediate text decoding.

\textbf{Backbones and latent budgets.}
Our main backbone is LLaMA-3.2-1B-Instruct~\citep{grattafiori2024llama}.
We distinguish the training latent-token budget, $T_{\mathrm{train}}$, from the number of latent steps executed at inference, $T_{\mathrm{infer}}$.
The main table pairs each implicit baseline with its WANDER variant at $T_{\mathrm{train}}=T_{\mathrm{infer}}=6$.
Section~\ref{sec:scaling_tokens} examines 16- and 32-token training and evaluation; separately, inference-budget sweeps hold six-token-trained models fixed.
We also evaluate LLaMA-3.2-3B-Instruct and Qwen3-0.6B.

\textbf{Training configuration.}
Our SIM-CoT implementation builds on CODI and follows the original SIM-CoT optimization schedule.
Six-token comparisons use $R=2$ and $\lambda=0.1$ for both CODI and SIM-CoT.
Implementation details appear in Appendix~\ref{sec:implementation}.

\subsection{Benchmark Results}
\label{sec:main_results}

We evaluate WANDER at a common six-token latent budget.
Table~\ref{tab:main-result-1-transposed-row} compares each implicit framework with and without WANDER, alongside explicit and direct-answer references.
Implicit-model results on all five benchmarks are mean accuracy $\pm$ sample SD across three evaluations; reference rows remain single-evaluation results.
All gains are calculated from unrounded means.

\newcommand{\diffbackboneincluded}{}
\input{tabs/diff_backbone}

\begin{figure*}[!t]
  \centering
  \setlength{\abovecaptionskip}{2pt}
  \makebox[\textwidth][c]{%
  \begin{minipage}[t]{0.39\textwidth}
    \centering
    \includegraphics[width=\linewidth,trim={12pt 6pt 12pt 6pt},clip]{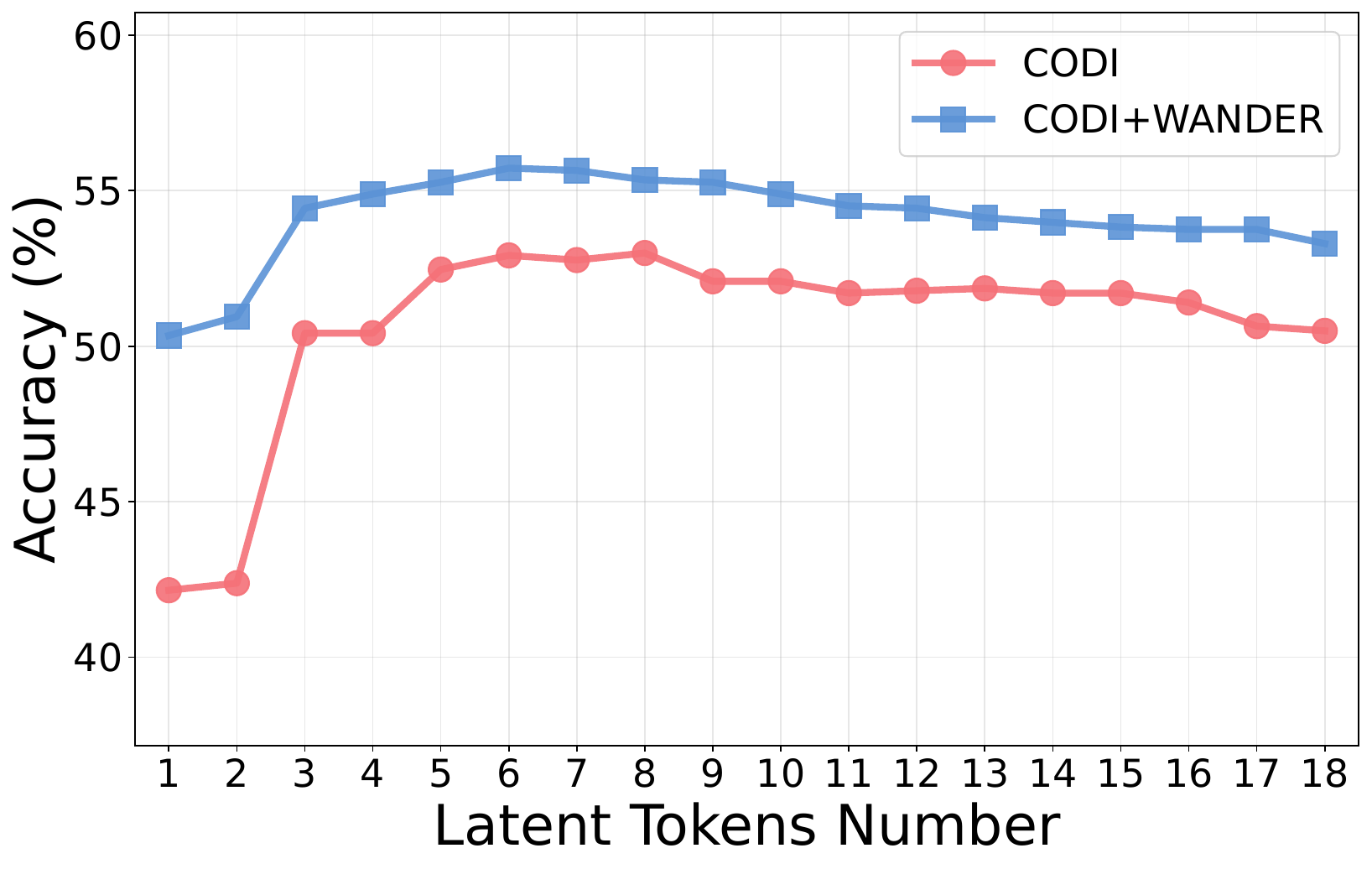}
    \par\small \textbf{(a)} CODI.
  \end{minipage}%
  \hspace{0.03\textwidth}%
  \begin{minipage}[t]{0.39\textwidth}
    \centering
    \includegraphics[width=\linewidth,trim={12pt 6pt 12pt 6pt},clip]{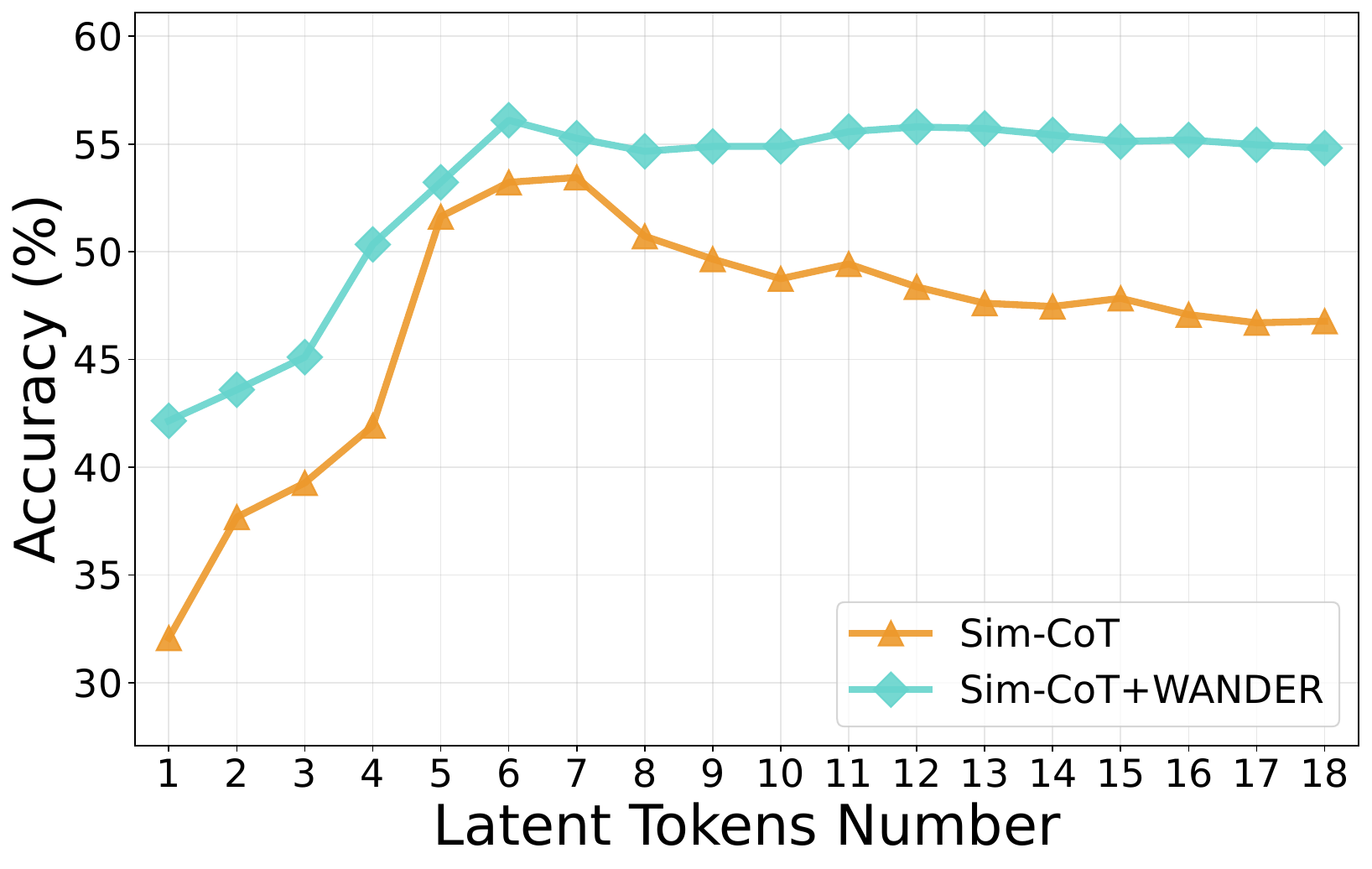}
    \par\small \textbf{(b)} SIM-CoT.
  \end{minipage}%
  }
  \caption{Inference-time latent-token scaling on GSM8K. Models are trained with six latent tokens, and the number of latent steps is varied at inference.}
  \label{fig:inference_latent_token_scaling}
\end{figure*}

\textbf{In-domain performance at six tokens.}
On GSM8K, WANDER improves mean accuracy by 1.16 percentage points for CODI and 1.24 for SIM-CoT.
Both frameworks also improve on CommonsenseQA under natural-language rationale supervision.
The explicit and direct-answer rows provide descriptive context rather than matched three-evaluation estimates of the regularization effect.

\textbf{Out-of-distribution performance at six tokens.}
Both frameworks improve on all three mathematical transfer benchmarks.
The largest transfer gain is 2.00 percentage points for SIM-CoT on SVAMP.

\paragraph{Accuracy across evaluations.}
WANDER increases all eight mathematical method--dataset means.
The unweighted four-task average improves by 0.62 percentage points for CODI and 1.15 for SIM-CoT.
This average excludes CommonsenseQA and gives each mathematical benchmark equal weight.

\paragraph{Answer changes on the full test set.}
Appendix~\ref{sec:checkpoint_answer_changes} reports the complete checkpoint-pair analysis.
The checkpoint identities remain unaligned with the three-evaluation summaries, so these counts are not used to estimate the Table~\ref{tab:main-result-1-transposed-row} gains.

\subsection{Latent-Token Scaling}
\label{sec:scaling_tokens}

We investigate latent-token scaling in two settings: changing the budget used for both training and evaluation, and varying inference length after six-token training.

\paragraph{Training and evaluating at larger budgets.}
We examine how the performance profile changes between the SIM-CoT + WANDER configurations trained and evaluated with 16 and 32 latent tokens.
The 32-token configuration scores 0.38 percentage points higher on GSM-Hard, whereas the 16-token configuration scores approximately half a percentage point higher on GSM8K, SVAMP, and ASDiv.
Across the four mathematical benchmarks, the two configurations differ by less than 0.6 percentage points despite a twofold difference in latent length.

\paragraph{Inference-time token scaling after fixed-budget training.}
Figure~\ref{fig:inference_latent_token_scaling} varies inference length from one to eighteen tokens for fixed models trained with six latent tokens.
For both frameworks, the WANDER curve remains above its unregularized counterpart throughout the plotted range of one to eighteen tokens.
The shapes of the curves differ beyond the training budget: unregularized SIM-CoT declines substantially after its peak near six to seven tokens, while SIM-CoT + WANDER remains near its six-token accuracy over the longer budgets.
CODI and CODI + WANDER both decline more gradually at the longer budgets, with a persistent separation between their curves.
Both regularized models reach high accuracy near the training budget, so WANDER's gains do not require longer inference trajectories.

\subsection{Robustness and Sensitivity Analysis}
\label{sec:robustness_sensitivity}

\paragraph{Backbone generalization.}
Table~\ref{tab:diff-backbone-results} compares SIM-CoT with and without WANDER on LLaMA-3.2-3B-Instruct and Qwen3-0.6B.
WANDER improves accuracy on all five benchmarks for both backbones, extending the result beyond the primary 1B model.
These single-evaluation comparisons complement the three-evaluation summary in Table~\ref{tab:main-result-1-transposed-row}.
The explicit CoT rows provide reference accuracies under their respective training configurations.

\begin{figure}[!t]
  \centering
  \includegraphics[width=\linewidth]{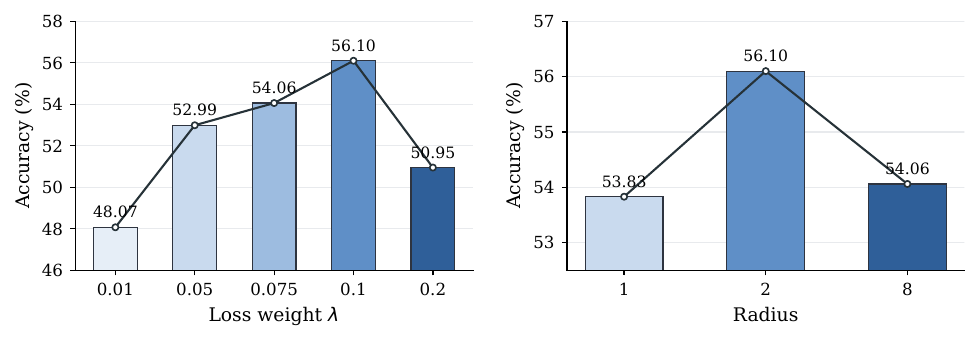}
  \caption{Sensitivity of GSM8K accuracy to the WANDER radius threshold $R$ and loss weight $\lambda$ under the six-token LLaMA-3.2-1B-Instruct setting.}
  \label{fig:hyperparam_sensitivity}
\end{figure}

\paragraph{Hyperparameter sensitivity.}
Figure~\ref{fig:hyperparam_sensitivity} reports a single-evaluation sweep with six latent tokens on LLaMA-3.2-1B-Instruct. At $\lambda=0.1$, all tested radii improve GSM8K accuracy, with $R=2$ performing best. All three radii also improve SVAMP, whereas $R=1$ underperforms the baseline on GSM-Hard. At $R=2$, only $\lambda=0.075$ and $0.1$ exceed the GSM8K baseline. The tested settings therefore show broader tolerance to radius than to loss weight. Appendix~\ref{app:sensitivity-details} gives the numerical results, separately from Table~\ref{tab:main-result-1-transposed-row}.

%% file: tabs/diff_backbone.tex
\begin{table*}[!t]
\caption{Answer accuracies on reasoning benchmarks.}
\label{tab:diff-backbone-results}
\centering
\renewcommand{\arraystretch}{1}
\scalebox{0.70}{
\begin{tabular}{
l|
p{3.6cm}
p{2.2cm}
p{2.5cm}
p{2.2cm}
p{2.2cm}
p{2.2cm}
}
\toprule
 & & \multicolumn{2}{c}{\textbf{In-domain}} & \multicolumn{3}{c}{\textbf{Out-of-domain}} \\
\cline{3-4}\cline{5-7}
Backbone & Method & \textbf{GSM8K} & \textbf{CommonsenseQA} & \textbf{SVAMP} & \textbf{GSM-Hard} & \textbf{ASDiv} \\
\midrule

\multirow{4}{*}{Qwen3-0.6B}
& CoT-SFT & 62.9 & 59.4 & 67.3 & 23.1 & 69.9 \\
& No-CoT & 16.7 & 46.4 & 51.6 & 5.5 & 55.0 \\
\cline{2-7}
& SIM-CoT & 57.2 & 54.7 & 46.5 & 16.9 & 54.9 \\
& \cellcolor{lightorange}SIM-CoT + WANDER & \cellcolor{lightorange}57.6 \textcolor{blue}{(+0.80\%)} & \cellcolor{lightorange}57.3 \textcolor{blue}{(+4.64\%)} & \cellcolor{lightorange}47.5 \textcolor{blue}{(+2.15\%)} & \cellcolor{lightorange}17.8 \textcolor{blue}{(+5.38\%)} & \cellcolor{lightorange}55.9 \textcolor{blue}{(+1.75\%)} \\
\midrule
  
  
\multirow{4}{*}{LLaMA-3.2-3B}
& CoT-SFT & 71.34 &  77.23 & 72.70 & 21.08 & 74.19 \\
& No-CoT & 17.4 &  79.12 & 43.0 & 5.7 & 35.7 \\
\cline{2-7}
& SIM-CoT & 60.0 & 78.6 & 73.3 & 14.3 & 72.2 \\
& \cellcolor{lightorange}SIM-CoT + WANDER & \cellcolor{lightorange}63.3 \textcolor{blue}{(+5.57\%)} & \cellcolor{lightorange}79.0 \textcolor{blue}{(+0.52\%)} & \cellcolor{lightorange}74.3 \textcolor{blue}{(+1.36\%)} & \cellcolor{lightorange}15.2 \textcolor{blue}{(+6.39\%)} & \cellcolor{lightorange}72.4 \textcolor{blue}{(+0.25\%)} \\
\bottomrule
\end{tabular}
}
\end{table*}

%% file: sections/sec-5_Discussions.tex
\section{Discussion}
\label{sec:discussion}

\subsection{Straightening Latent Trajectories: Geodesic Deviation}
Latent reasoning trajectories can follow non-linear paths. A natural hypothesis is whether "straightening" these paths toward a shortest path connecting their start and end states could lead to more direct, efficient reasoning.

To test this idea, we implement \textbf{Geodesic Deviation Loss} ($\mathcal{L}_{GDL}$) in hyperbolic space, where a geodesic is the analogue of a straight line. For hyperbolic states $x_1,\ldots,x_T\in\mathbb{H}^D$, let $\gamma:[0,1]\to\mathbb{H}^D$ be the constant-speed geodesic joining $x_1$ and $x_T$. We set $\hat{x}_t=\gamma((t-1)/(T-1))$ and penalize the hyperbolic distance to these reference positions:
\begin{equation}
\mathcal{L}_{GDL}=\frac{1}{T}\sum_{t=1}^{T}d_{\mathbb{H}}(x_t,\hat{x}_t).
\end{equation}

\begin{figure}[t]
  \centering
  \includegraphics[width=0.76\linewidth]{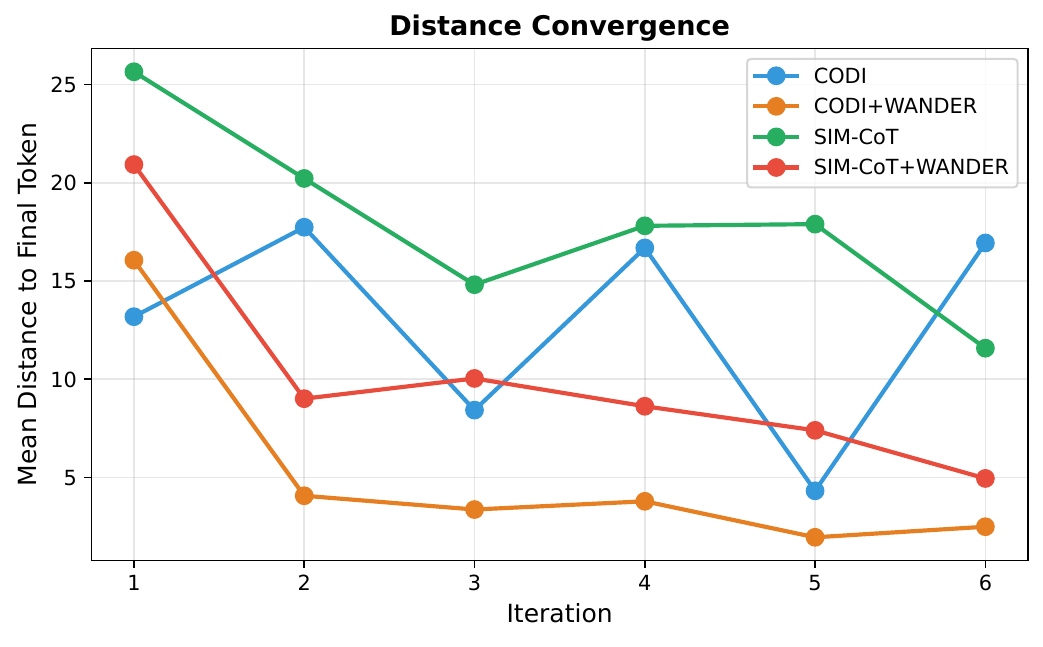}
  \par\vspace{2pt}
  \includegraphics[width=0.76\linewidth]{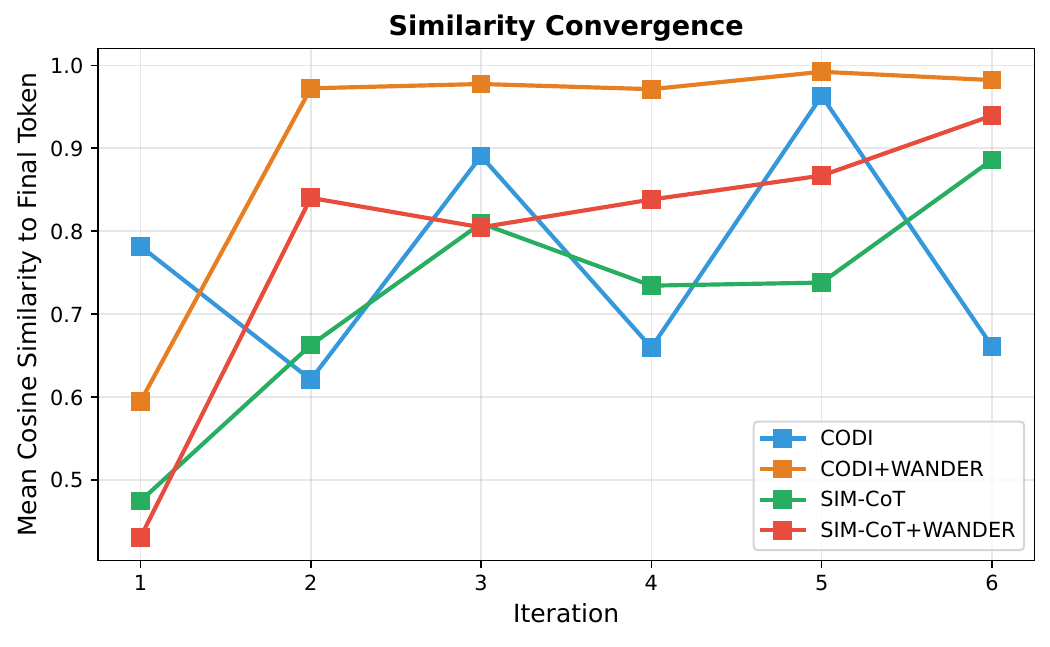}
  \par
\caption{\textbf{Geometry relative to each trajectory's final latent state.}
Mean distance $d_t$ (top) and cosine similarity $s_t$ (bottom) for the six plotted intermediate steps, using the recorded terminal state as the reference.
Later-step profiles show lower distances and generally higher cosine similarities for the regularized models.}
    \label{fig:appendix-conv-curves}
\end{figure}

WANDER instead penalizes radial excess beyond $R$ around the trajectory centroid, without assigning intermediate states to positions along a prescribed path.

These geometry ablations are separate from the three-evaluation mathematical results in Table~\ref{tab:main-result-1-transposed-row}.
In Figure~\ref{fig:geometry_constraint_compare}, the geodesic-loss variant reaches 53.37\% accuracy, compared with 53.22\% for SIM-CoT and 56.10\% for WANDER. The geodesic variant yields only a small improvement over the baseline, while WANDER provides the larger gain in this comparison.

\input{tabs/geometry-constraint-compare}

\subsection{Geometric Priors: Euclidean vs. Hyperbolic Space}

We test whether replacing WANDER's Euclidean prior with hyperbolic geometry, whose exponential volume growth supports low-distortion hierarchical embeddings, improves performance~\citep{khrulkov2020hyperbolic}.
We use the Lorentz model, mapping latent states to the hyperboloid and applying the centripetal constraint around their Lorentzian centroid (Appendix~\ref{app:hyperbolic-centroid}).

As summarized in Figure~\ref{fig:geometry_constraint_compare}, the hyperbolic centroid variant does not improve over the Euclidean formulation. It reaches 53.53\% accuracy, compared with 56.10\% for Euclidean WANDER.

%
%
%
%
\subsection{Geometry Relative to the Final Latent State}
\label{sec:appendix-distance-alignment}

Figure~\ref{fig:appendix-conv-curves} compares six intermediate positions with each trajectory's recorded final latent state $z_T$ on GSM8K.
For each sequence, we compute $d_t=\|z_t-z_T\|_2$ and $s_t=\cos(z_t,z_T)$.
The later-step distance and cosine patterns in CODI and SIM-CoT suggest more consistent organization around the terminal representation.
This is consistent with centroid-based radial-excess control containing large excursions while the base objective guides computation.

%% file: tabs/geometry-constraint-compare.tex
\begin{figure}[t]
  \centering
  \includegraphics[width=0.84\linewidth]{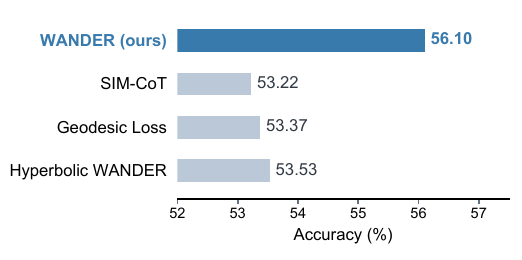}
  \caption{Separate geometry-ablation comparison of SIM-CoT trajectory variants on GSM8K-Aug. The accuracy axis is truncated to 52--57.5\% to show between-method differences.}
  \label{fig:geometry_constraint_compare}
\end{figure}

%% file: sections/sec-6_Conclusion.tex
\section{Conclusion and Limitation}
\label{sec:conclusion}

We propose WANDER, a lightweight hinge-style trust-region regularizer that stabilizes implicit reasoning trajectories by penalizing only latent states outside a per-sample centroid radius.
WANDER is training-only, plug-and-play, and adds zero inference-time overhead.
Empirically, it generally improves implicit reasoning performance, especially in latent-token scaling experiments where unconstrained baselines degrade while WANDER remains stable.
These results show that simple geometric regularization can improve latent-reasoning stability without auxiliary decoders or intermediate textual supervision.
A remaining limitation is that WANDER, like other implicit reasoning methods, operates on continuous states that are less interpretable than explicit CoT rationales; improving the interpretability of latent reasoning remains future work.

%% file: sections/sec-7_Appendix.tex
\appendix
\onecolumn
    {\LARGE \textbf{Appendix}}
    \vspace{1em}

\section{Impact Statement}
\label{sec:impactStatement}
This paper presents work whose goal is to advance the field of Machine Learning by improving the stability of implicit reasoning in large language models. The proposed method introduces a lightweight geometric regularization mechanism that constrains latent reasoning trajectories, enhancing robustness without incurring additional inference-time cost. 

By improving the reliability of continuous latent reasoning, this work may contribute to more stable behavior in reasoning-oriented language models, particularly in settings that require deeper or longer internal computation. In addition, the proposed approach is model-agnostic and parameter-efficient, which may help reduce computational overhead and associated environmental costs when deployed at scale. Despite these potential benefits, models using this approach may still produce incorrect answers.

\section{Implementation Details}
\label{sec:implementation}
To ensure fair comparison and isolate the effect of our proposed geometric regularization, we strictly follow the original implementations and training configurations of all baseline methods. This design choice ensures that observed performance differences are not confounded by variations in optimization schedules or hyperparameter settings. For any unspecified details, we refer readers to the corresponding original publications.

For all experiments on both GSM8K and CommonsenseQA, we adopt the same model architectures, data preprocessing pipelines, and training protocols as reported in the respective original works.

\paragraph{Hardware Information.} We perform all experiments on multiple machines with NVIDIA A800 80GB GPUs running CUDA Version 12.8. 

\paragraph{Coconut Training Setup}
We reproduce Coconut following the setup in~\citep{2025_ICLR-Workshop_Coconut_Traning-Large-Language-Models-to-Reason-in-a-Continuous-Latent-Space}. The LLaMA-1B models are trained with a fixed learning rate of $1\times10^{-4}$, where each implicit latent corresponds to two implicit tokens. We apply the original curriculum strategy: every three epochs, one explicit reasoning step is replaced by an implicit latent token until the sequence is fully implicit. Training then continues for an additional 15 epochs.

\paragraph{CODI Training Setup}
For CODI, we follow the configuration in~\citep{2025_arXiv_CODI_CODI=Compressing-Chain-of-thought-into-Continuous-Space-via-Self-distillation}. The effective batch size is set to 128 with \texttt{bfloat16} precision. Using a learning rate of $8\times10^{-4}$, we train for 10 epochs, matching the original implementation.

\paragraph{SIM-CoT Training Setup}
We reproduce SIM-CoT by \textbf{implementing its methodology upon the CODI framework.} The effective batch size is set to 128, and training is conducted using \texttt{bfloat16} precision. All remaining optimization settings, including the learning rate schedule and number of epochs, are kept identical to those reported in the original SIM-CoT work.

\section{Datasets}
\label{sec:datasets}



\begin{table}[!b]
\centering
\label{tab:dataset-stats}
\renewcommand{\arraystretch}{1.2}

\begin{minipage}{0.48\linewidth}
\centering
\renewcommand{\arraystretch}{1.2}
\captionof{table}{Training datasets.}
\label{tab:training-stats}
\scalebox{0.8}{
    \begin{tabular}{p{4cm} p{1.8cm} p{1.8cm}}
    \toprule
    \textbf{Dataset} & \textbf{Train Size} & \textbf{Test Size} \\
    \midrule
    GSM8K-Aug & 386K & 1.32K \\
    CommonsenseQA-CoT & 8.2K & 1.22K \\
    \bottomrule
    \end{tabular}
}
\end{minipage}
\hfill
\begin{minipage}{0.48\linewidth}
\centering
\captionof{table}{Evaluation benchmarks.}
\label{tab:evaluation-stats}
\scalebox{0.8}{
    \begin{tabular}{p{3cm} p{2cm}}
    \toprule
    \textbf{Dataset} & \textbf{Size} \\
    \midrule
    SVAMP & 1K \\
    GSM-Hard & 1.32K \\
    ASDiv & 2.31K \\
    \bottomrule
    \end{tabular}
}
\end{minipage}

\end{table}

\paragraph{Examples}

Representative examples from each dataset are provided in Table~\ref{tab:dataset-examples} to illustrate the input--output formats and reasoning characteristics across different benchmarks.
\begin{table*}[!t]
\centering
\caption{Dataset Examples}

\resizebox{\textwidth}{!}{
\label{tab:dataset-examples}
\begin{tabular}{p{2.5cm} p{6cm} p{2cm} p{6cm} }
\hline
\textbf{Dataset} & \textbf{Question} & \textbf{Answer} & \textbf{CoT}  \\
\hline
GSM8k-Aug &
John begins his hike at 8:30 AM and finishes at 6:30 PM. He rests for 20 minutes at noon, 15 minutes in the afternoon and 30 minutes before finishing his hike. How many hours did he spend hiking? &
8.92 &
\texttt{<<18.5-8.5=10>> <<20+15+30=65>> <<65/60=1.08333>> <<10-1.08333=8.91667>>} \\
\hline

CommonsenseQA-CoT &
Question: The fox walked from the city into the forest, what was it looking for?
Choices:
A: pretty flowers.
B: hen house
C: natural habitat
D: storybook
E: dense forest
&
C &
The fox, being a wild animal, would typically seek its natural habitat when moving from the city into the forest. Options like "pretty flowers," "hen house," and "storybook" do not align with a fox's natural behavior, while "dense forest" describes the environment but not the fox's purpose. Therefore, "natural habitat" is the most logical choice. \\

\hline

asdiv &
At Mrs. Hilt's house, there was 29 inches of snow, and Brecknock Elementary School received 17 inches of snow. &
12 (inches of snow) &
29-17=12 \\

\hline

gsm-hard &
A robe takes 2287720 bolts of blue fiber and half that much white fiber. How many bolts in total does it take?&
3431580.0 &
-- \\

\hline

SVAMP &
Paul got a box of 110 crayons for his birthday. During the school year he gave 90 crayons to his friends while he lost 412 crayons. How many more crayons did he lose than those he gave to his friends?&
322 &
-- \\

\hline
\end{tabular}
}
\end{table*}

\paragraph{Statistics}

The statistics of the training datasets are summarized in Table~\ref{tab:training-stats}, while the statistics of the evaluation benchmarks, which are strictly held out from training, are reported in Table~\ref{tab:evaluation-stats}.

\begin{table}[!t]
\centering
\caption{Existing assets used in this work and their licenses or terms of use.}
\label{tab:asset-licenses}
\small
\renewcommand{\arraystretch}{1.12}
\begin{tabular}{@{}p{4.0cm}p{9.2cm}@{}}
\toprule
\textbf{Asset} & \textbf{License / Terms} \\
\midrule
GSM8K & MIT License \\
GSM8K-Aug & Apache-2.0 for the GSM8K-Aug release; MIT License for original GSM8K \\
CommonsenseQA-CoT & MIT License for CommonsenseQA; CC BY 4.0 for generated CoT annotations \\
SVAMP & MIT License \\
GSM-Hard & MIT License for GSM-Hard; MIT License for original GSM8K \\
ASDiv & CC BY-NC 4.0 \\
LLaMA-3.2-1B-Instruct & Llama 3.2 Community License \\
LLaMA-3.2-3B-Instruct & Llama 3.2 Community License \\
Qwen3-0.6B & Apache-2.0 License \\
\bottomrule
\end{tabular}
\end{table}
\FloatBarrier

\section{Radial Excess and Recurrent Influence: Theoretical Derivations}
\label{app:theory}

This section derives the tail characterization and recurrent sensitivity bound presented in Section~\ref{sec:theory}.
For a trajectory \(Z=\{z_t\}_{t=1}^{T}\), let
\begin{equation}
    \begin{aligned}
        \mu&=\frac{1}{T}\sum_{t=1}^{T}z_t,
        & r_t&=\|z_t-\mu\|_2,\\
        \rho_t&=(r_t-R)_+,
        & \mathcal{L}_{\mathrm{WANDER}}&=\frac{1}{T}\sum_{t=1}^{T}\rho_t,
    \end{aligned}
    \label{eq:app_radial_notation}
\end{equation}
where \(R>0\) and \(T\ge1\).

\subsection{Integrated-Tail Identity and Exceedance Bound}
\label{app:radial_tail}

For every nonnegative \(\rho_t\),
\begin{equation}
    \rho_t
    =\int_0^\infty\mathbf{1}\{\rho_t>s\}\,\mathrm{d}s
    =\int_0^\infty\mathbf{1}\{r_t>R+s\}\,\mathrm{d}s.
    \label{eq:app_layer_cake}
\end{equation}
Averaging over the finite trajectory and interchanging the sum and integral gives
\begin{align}
    \mathcal{L}_{\mathrm{WANDER}}
    &=\frac{1}{T}\sum_{t=1}^{T}
      \int_0^\infty\mathbf{1}\{r_t>R+s\}\,\mathrm{d}s\\
    &=\int_0^\infty
      \frac{1}{T}\sum_{t=1}^{T}\mathbf{1}\{r_t>R+s\}\,\mathrm{d}s,
    \label{eq:app_integrated_tail}
\end{align}
which proves Equation~\eqref{eq:sircl_tail}.
The integrand is the empirical fraction of states whose radial excess exceeds \(s\).
Each state contributes an interval of length \(\rho_t\), so the area aggregates exceedance frequency over all excess thresholds.

The exceedance bound follows by applying Markov's inequality to these empirical excesses.
For any \(\delta>0\), the pointwise inequality
\(\delta\mathbf{1}\{\rho_t>\delta\}\le\rho_t\) implies
\begin{equation}
    \frac{1}{T}\left|\left\{t:r_t>R+\delta\right\}\right|
    =\frac{1}{T}\sum_{t=1}^{T}\mathbf{1}\{\rho_t>\delta\}
    \le\frac{1}{T\delta}\sum_{t=1}^{T}\rho_t
    =\frac{\mathcal{L}_{\mathrm{WANDER}}}{\delta}.
    \label{eq:markov_tail_bound}
\end{equation}
When \(\mathcal{L}_{\mathrm{WANDER}}\le\epsilon\), this gives Equation~\eqref{eq:tail_bound}.

\subsection{Fixed-Centroid Radial Reference}
\label{app:radial_reference}

Fix the model parameters \(\theta\), input \(x\), latent budget \(T\), and deterministic evaluation procedure.
First obtain the original trajectory using Equation~\eqref{eq:latent_update} and compute its centroid \(\mu\).
Keep this original centroid fixed in every subsequent comparison.
Define the radial clipping map
\begin{equation}
    C_{\mu,R}(z)=
    \begin{cases}
        z, & \|z-\mu\|_2\le R,\\
        \mu+\dfrac{R}{\|z-\mu\|_2}(z-\mu),
          & \|z-\mu\|_2>R.
    \end{cases}
    \label{eq:radial_clip}
\end{equation}
For an outside state, subtracting the clipped vector gives
\begin{equation}
    z-C_{\mu,R}(z)
    =\left(1-\frac{R}{\|z-\mu\|_2}\right)(z-\mu).
    \label{eq:app_clip_displacement}
\end{equation}
Its Euclidean norm is \(\|z-\mu\|_2-R\); for an inside state, the displacement is zero.
Consequently, for every original state,
\begin{equation}
    \|z_t-C_{\mu,R}(z_t)\|_2=\rho_t.
    \label{eq:app_excess_displacement}
\end{equation}
This identity expresses radial excess as the feedback change required to move an original state to the reference region.

\subsection{Hybrid Computations and Suffix Sensitivity}
\label{app:hybrid_sensitivity}

Construct \(T+1\) runs indexed by \(k=0,\ldots,T\), with a common initial prefix
\(U_k^{(0)}=U^{(0)}\).
Run \(k\) uses ordinary feedback for its first \(k\) latent steps and clipped feedback for every remaining step:
\begin{align}
    \widetilde z_{k,t}
    &=H_\theta(U_k^{(t-1)}),\\
    v_{k,t}
    &=\begin{cases}
        \widetilde z_{k,t}, & t\le k,\\
        C_{\mu,R}(\widetilde z_{k,t}), & t>k,
      \end{cases}\\
    U_k^{(t)}&=U_k^{(t-1)}\oplus v_{k,t},
    \qquad t=1,\ldots,T.
    \label{eq:app_hybrid_updates}
\end{align}
Thus, every run recomputes all states from its own evolving prefix, using the same fixed \(\mu\) and \(R\).
Let \(o^{(k)}\in\mathbb{R}^{V}\) be its next-answer-token logit vector.
For any later answer position, append the same fixed answer-token prefix in all runs before evaluating that position's logits.
The endpoints satisfy
\begin{equation}
    o^{(T)}=o_{\mathrm{original}},
    \qquad
    o^{(0)}=o_{\mathrm{reference}}.
    \label{eq:app_hybrid_endpoints}
\end{equation}

Adjacent runs \(t\) and \(t-1\) both use ordinary feedback through step \(t-1\).
Because the initial prefix and evaluation procedure are identical, their prefixes through this step equal the original prefix \(U^{(t-1)}\).
Both therefore generate the original raw state \(z_t\) at step \(t\).
Run \(t\) appends \(z_t\), whereas run \(t-1\) appends \(C_{\mu,R}(z_t)\); all later steps in both runs use clipped feedback.

Define \(\Psi_{t,R}(v)\) as follows: append \(v\) directly to the shared prefix \(U^{(t-1)}\) at step \(t\), recompute the remaining latent steps with \(C_{\mu,R}\) applied before feedback at each step \(j>t\), and return the specified answer logits.
At step \(t\), the supplied \(v\) is appended as given; clipping is applied only during the later latent steps in this suffix computation.
Hence
\begin{equation}
    o^{(t)}=\Psi_{t,R}(z_t),
    \qquad
    o^{(t-1)}=\Psi_{t,R}(C_{\mu,R}(z_t)).
    \label{eq:app_adjacent_logits}
\end{equation}

For each \(t\), assume there is a finite \(w_t\ge0\) such that
\begin{equation}
    \|\Psi_{t,R}(v)-\Psi_{t,R}(v')\|_\infty
    \le w_t\|v-v'\|_2
    \label{eq:suffix_sensitivity}
\end{equation}
for all \(v,v'\) on the line segment
\begin{equation}
    \mathcal{S}_t
    =\{(1-a)z_t+aC_{\mu,R}(z_t):a\in[0,1]\}.
    \label{eq:app_sensitivity_segment}
\end{equation}
This local sensitivity includes the effects of the perturbed feedback on all later latent states, their clipping operations, and the final decoding computation.

\subsection{Cumulative Output Influence of Radial Excess}
\label{app:recurrent_bound}

\begin{proposition}[Recurrent sensitivity to radial excess]
Under the fixed-centroid construction and sensitivity conditions above, let
\(W_T=\max_{1\le t\le T}w_t\).
Then
\begin{equation}
    \|o_{\mathrm{original}}-o_{\mathrm{reference}}\|_\infty
    \le\sum_{t=1}^{T}w_t\rho_t
    \le W_T\,T\,\mathcal{L}_{\mathrm{WANDER}}.
    \label{eq:app_radial_output_bound}
\end{equation}
\label{prop:radial_recurrent_influence}
\end{proposition}

\begin{proof}
For each adjacent pair, Equations~\eqref{eq:app_adjacent_logits} and~\eqref{eq:suffix_sensitivity} give
\begin{align}
    \|o^{(t)}-o^{(t-1)}\|_\infty
    &=\|\Psi_{t,R}(z_t)-\Psi_{t,R}(C_{\mu,R}(z_t))\|_\infty\\
    &\le w_t\|z_t-C_{\mu,R}(z_t)\|_2
     =w_t\rho_t,
    \label{eq:app_adjacent_bound}
\end{align}
where the last equality follows from Equation~\eqref{eq:app_excess_displacement}.
Using the endpoint identities in Equation~\eqref{eq:app_hybrid_endpoints}, telescope the difference:
\begin{equation}
    o_{\mathrm{original}}-o_{\mathrm{reference}}
    =\sum_{t=1}^{T}\bigl(o^{(t)}-o^{(t-1)}\bigr).
    \label{eq:app_telescope}
\end{equation}
The triangle inequality and Equation~\eqref{eq:app_adjacent_bound} yield
\begin{equation}
    \|o_{\mathrm{original}}-o_{\mathrm{reference}}\|_\infty
    \le\sum_{t=1}^{T}\|o^{(t)}-o^{(t-1)}\|_\infty
    \le\sum_{t=1}^{T}w_t\rho_t.
    \label{eq:app_weighted_bound}
\end{equation}
Finally, since all \(\rho_t\) are nonnegative,
\begin{equation}
    \sum_{t=1}^{T}w_t\rho_t
    \le W_T\sum_{t=1}^{T}\rho_t
    =W_T\,T\,\mathcal{L}_{\mathrm{WANDER}}.
    \label{eq:app_relaxed_bound}
\end{equation}
\end{proof}

The weighted bound retains the position-dependent sensitivity of each feedback state.
Its relaxed form separates the total radial excess from a uniform sensitivity bound: \(T\mathcal{L}_{\mathrm{WANDER}}\) is the total excess across the chain, and \(W_T\) bounds its downstream influence per unit displacement.
At the same mean excess, increasing the latent budget increases this total, while the weights specify how strongly the affected steps participate in subsequent computation.
These quantities connect selective geometric control during training to the cumulative sensitivity of a recursively generated trajectory.


\section{Additional Experimental Details}
\label{app:additional_experiments}

\subsection{Checkpoint-Pair Answer Changes}
\label{sec:checkpoint_answer_changes}

\paragraph{Answer changes on the full test set.}
In a separate checkpoint analysis, we compare predictions before and after adding WANDER on all 1,319 GSM8K questions.
For CODI, 125 previously incorrect answers become correct and 83 previously correct answers become incorrect, yielding a net gain of 42 correct answers.
The remaining questions comprise 610 answers that remain correct and 501 that remain incorrect.
For SIM-CoT, 117 answers are recovered and 81 are lost, for a net gain of 36; 620 remain correct and 501 remain incorrect.
The net gains correspond to 3.18 and 2.73 percentage points for these checkpoint pairs.
This decomposition shows that both models correct more answers than they lose while retaining a substantial set of unchanged predictions.
It describes changes to individual answers for the analyzed checkpoints, separately from the three-evaluation means above; the checkpoint identities remain to be aligned.

\subsection{Hyperbolic-Centroid Implementation}
\label{app:hyperbolic-centroid}

For the hyperbolic centroid variant, we use the Lorentz model. Given a tangent-space input $v\in\mathbb{R}^D$ corresponding to a latent state, we map it to the hyperboloid $\mathbb{H}^D$ using the exponential map at the origin:
\[
x = \exp_{0}(v).
\]
The trajectory center is then computed as the Lorentzian centroid:
\[
\mu = \frac{\sum_i w_i x_i}{\sqrt{-\langle \sum_i w_i x_i, \sum_i w_i x_i\rangle_L/k}},
\]
where $k>0$ sets the hyperboloid scale and $\langle\cdot,\cdot\rangle_L$ denotes the Lorentzian inner product. The centripetal constraint is subsequently applied using the hyperbolic distance $d_{\mathbb{H}}(x_i,\mu)$.

\subsection{Hyperparameter Sensitivity Details}
\label{app:sensitivity-details}
We examine $R$ and $\lambda$ in a single-evaluation sensitivity sweep on GSM8K using LLaMA-3.2-1B-Instruct with six latent tokens (Figure~\ref{fig:hyperparam_sensitivity}). This sweep is separate from the three-evaluation results in Table~\ref{tab:main-result-1-transposed-row}.
With $\lambda=0.1$, all three tested radii improve over the 53.22\% SIM-CoT baseline: 53.83\% at $R=1$, 56.10\% at $R=2$, and 54.06\% at $R=8$.

At the same $\lambda=0.1$, the radius sweep also evaluates SVAMP and GSM-Hard.
On SVAMP, all three radii exceed the 60.2\% SIM-CoT baseline: 60.4\% at $R=1$, 60.6\% at $R=2$, and 60.5\% at $R=8$.
On GSM-Hard, the corresponding accuracies are 11.98\%, 12.74\%, and 12.59\%, compared with the 12.4\% baseline.
Here, $R=2$ and $R=8$ improve accuracy, whereas $R=1$ is below the baseline.

At $R=2$, both $\lambda=0.075$ and $0.1$ exceed the baseline, reaching 54.06\% and 56.10\%, respectively.
The remaining tested weights yield lower accuracy, so the broadest tolerance observed here concerns the radius rather than the loss weight.